\documentclass[10pt,twocolumn,letterpaper]{article}
\usepackage[pagenumbers]{cvpr}

\usepackage{cuted} 

\usepackage{currfile} 

\usepackage{caption} 

\usepackage{amsmath,amssymb,booktabs,graphicx}
\usepackage{microtype}
\definecolor{cvprblue}{rgb}{0.21,0.49,0.74}
\usepackage[breaklinks,colorlinks,allcolors=cvprblue]{hyperref}

\title{CoopRefine: Point-Guided Box Refinement for Communication-Efficient Cooperative Perception}
\author{
  Junhao Wang$^{1}$ \quad Enshu Wang$^{1}$ \quad Hongfei Xue$^{2}$ \quad Yi Zhu$^{3}$\\
  Yunnan Yu$^{4}$ \quad Jingxiang Hao$^{1}$ \quad Pu Wang$^{2}$ \quad Libing Wu$^{1}$\\[0.5em]
  \normalsize $^{1}$Wuhan University \quad $^{2}$University of North Carolina at Charlotte\\
  \normalsize $^{3}$Wayne State University \quad $^{4}$State University of New York at Buffalo
}

\begin{document}
\maketitle
\begin{abstract}
Cooperative perception shares complementary observations across viewpoints to mitigate occlusions and blind spots. However, feature extraction and fusion can obscure fine-grained geometric details in point clouds, leaving the positions, dimensions, and orientations of initial bounding boxes imprecise. To address this problem, we propose CoopRefine, a communication-efficient cooperative perception framework that transmits compressed cooperative point clouds and uses the same ego and cooperative point clouds for scene-level initial detection and subsequent object-level box refinement at the receiver. In the first stage, Ego-Guided Spatiotemporal Evidence Enhancement (EG-SEE) combines historical feature fusion with ego-guided residual enhancement to improve the bird's-eye view (BEV) features shared by initial detection and refinement. In the second stage, our core module, Source-Aware Cross-Level Box Refinement (SCBR), uses receiver-generated initial boxes to guide separate re-encoding of local ego and cooperative points. It combines the resulting fine-grained local geometric features with the enhanced BEV features and explicit geometric descriptors to refine box localization without additional communication. Experiments on OPV2V, DAIR-V2X, and V2XSet demonstrate that CoopRefine achieves state-of-the-art BEV AP@0.7 and a superior accuracy--communication trade-off.
\end{abstract}

\section{Introduction}
\label{sec:intro}

Single-vehicle perception is constrained by occlusions, a limited field of view, and finite sensing range~\cite{Xu2022V2XViT,Bai2024CooperativeSurvey}. Cooperative perception integrates complementary observations from vehicles and roadside infrastructure through vehicle-to-everything (V2X) communication, extending coverage and helping detect occluded objects~\cite{Xu2022OPV2V,Yu2022DAIRV2X,Xu2023V2V4Real,Zimmer2024TUMTraf}.
Existing methods exchange point clouds~\cite{Chen2019Cooper,Arnold2022Infrastructure,Zhang2021EMP,Khan2024VRF,Han2026CoLC}, intermediate bird's-eye view (BEV) features~\cite{Wang2020V2VNet,Li2021DiscoNet,Xu2022V2XViT,Qiao2023AdaptiveFusion,Xu2023CoBEVT}, or detection boxes~\cite{Xu2022OPV2V,Shi2022VIPS,Xu2023MAPF,Liu2025mmCooper,Xu2025CoSDH}, which differ in communication cost and the information available for cooperative detection.

Among them, point-cloud transmission preserves access to the spatial distribution of observations and reduces dependence on the sender's learned feature representation~\cite{Han2026CoLC}. It also allows the receiver to re-encode the received points according to the needs of subsequent detection stages. However, dense point clouds incur substantial communication cost, motivating point selection and compression to fit limited communication budgets~\cite{Zhang2021EMP,Qiu2022AutoCast,Han2026CoLC,You2025RENO}. Within a fixed communication budget, the receiver must therefore make effective use of the retained geometric information to achieve accurate box localization.

\begin{figure}[t]
\centering
\includegraphics[width=\linewidth]{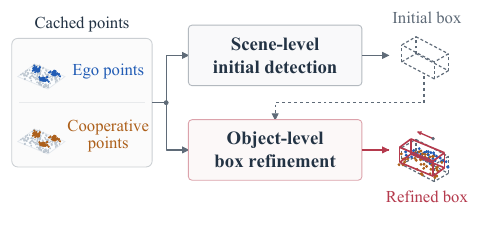}
\caption{CoopRefine uses the same point clouds for scene-level initial detection and object-level refinement. Receiver-generated boxes guide source-separated point retrieval without additional communication.}
\label{fig:reuse_concept}
\end{figure}

The receiver encodes the retained points into BEV features and predicts initial boxes from the fused representation in scene-level initial detection. Feature aggregation can obscure fine-grained local details that help determine a box's position, dimensions, and orientation~\cite{Shi2020PVRCNN,Li2021LiDARRCNN,Sheng2021CT3D}. Yet each initial box gives the receiver a spatial reference~\cite{Shi2019PointRCNN,Li2021LiDARRCNN} for retrieving these details from the same point clouds, which motivates our research question: \textit{can the receiver use this reference to extract fine-grained local geometric features from the ego and cooperative point clouds already used for initial detection, improving localization without additional communication?} Figure~\ref{fig:reuse_concept} illustrates this idea.

We propose CoopRefine, a communication-efficient cooperative perception framework in which the receiver uses the same ego and cooperative point clouds for scene-level initial detection and subsequent object-level box refinement. Its core module, Source-Aware Cross-Level Box Refinement (SCBR), separately re-encodes local points from each source around the initial boxes predicted from spatiotemporally fused BEV features. This preserves source identity and allows SCBR to exploit complementary geometry across viewpoints. The resulting fine-grained local geometric features capture local structure, the spatiotemporally fused BEV features add scene and historical context, and explicit geometric descriptors capture local point statistics, initial box attributes, and relationships between the two sources. SCBR combines these three categories of information to predict box corrections and uses a geometry-conditioned gate to adjust their magnitude. To retain useful points for both stages within the communication budget, the sender combines a learned point selector guided by detection and refinement supervision with multiscale sparse occupancy coding~\cite{You2025RENO}.

To enhance the BEV representation shared by both stages, we design Ego-Guided Spatiotemporal Evidence Enhancement (EG-SEE). It fuses current and aligned historical features, then uses ego BEV features to retrieve local features from the current spatially fused representation and add them as a gated residual.

Our main contributions are as follows.
\begin{itemize}
    \item \textbf{Source-aware cross-level box refinement.} CoopRefine's core module SCBR uses receiver-generated initial boxes to separately re-encode retained ego and cooperative points. It combines fine-grained local geometric features, spatiotemporally fused BEV features, and explicit geometric descriptors to refine boxes without additional communication.
    \item \textbf{Ego-guided spatiotemporal evidence enhancement.} EG-SEE enhances the BEV representation shared by detection and refinement through temporal fusion followed by ego-guided local retrieval from current spatial features and gated residual addition.
    \item \textbf{Experimental validation.} Experiments on simulated OPV2V and V2XSet and real-world DAIR-V2X validate our components and demonstrate state-of-the-art BEV AP@0.7 and a superior accuracy--communication trade-off.
\end{itemize}

\begin{figure*}[!t]
\centering
\includegraphics[width=\textwidth]{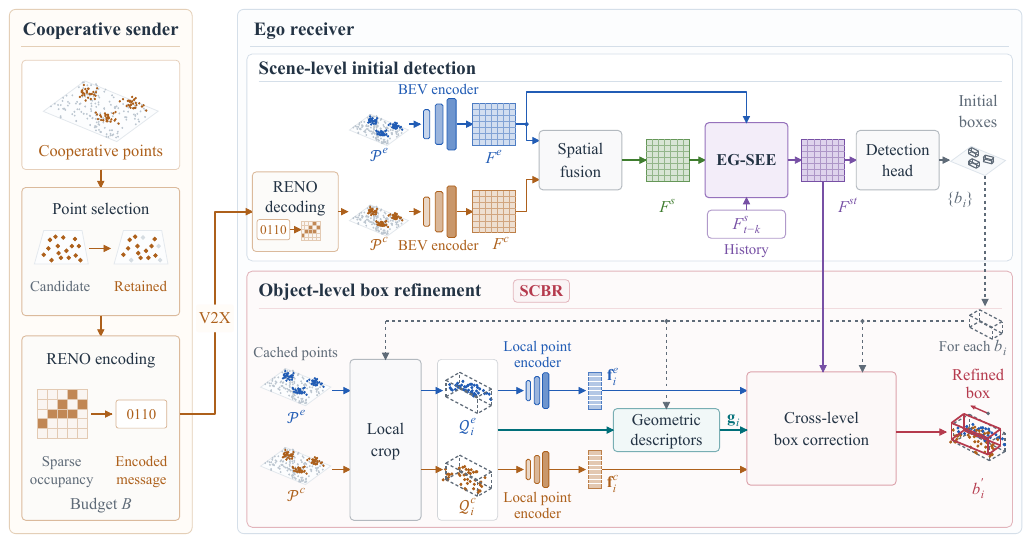}
\caption{Overview of CoopRefine. Compressed points support initial detection and SCBR. EG-SEE fuses historical features and adds ego-guided current-frame features through gated residual enhancement. SCBR combines source-separated point features, BEV context, and geometric descriptors. Solid and dashed arrows indicate data flow and initial-box guidance, respectively. Repeated symbols denote the same retained data.}
\label{fig:framework}
\end{figure*}

\section{Related Work}
\label{sec:related}

\noindent \textbf{Communication-efficient cooperative perception.}
Cooperative detectors exchange point clouds, intermediate features, or detection boxes~\cite{Xu2022OPV2V}. Feature-based methods fuse shared representations through pooling~\cite{Chen2019FCooper}, graph-based aggregation~\cite{Wang2020V2VNet,Li2021DiscoNet}, or cross-agent attention~\cite{Xu2022V2XViT,Xu2023CoBEVT}. To reduce feature traffic, Where2comm, ERMVP, and FadeLead use spatial selection, hierarchical feature sampling, and context-enriched foreground sharing, respectively~\cite{Hu2022Where2comm,Zhang2024ERMVP,Wu2026FadeLead}. InfoCom uses compact feature encoding~\cite{Wei2026InfoCom}, INSTINCT exchanges sparse instance features~\cite{Xu2025INSTINCT}, and CoSDH complements feature sharing with compact box messages~\cite{Xu2025CoSDH}. In point-cloud collaboration, Cooper merges aligned LiDAR points~\cite{Chen2019Cooper}, AutoCast shares selected point clusters~\cite{Qiu2022AutoCast}, and CoLC uses foreground-aware point sampling and receiver-side pillar feature completion~\cite{Han2026CoLC}. Multiscale sparse coding compresses point geometry~\cite{Wang2023SparsePCGC,You2025RENO}. CoopRefine couples RENO with point selection for detection and refinement.

\noindent \textbf{Cooperative box refinement.}
Single-agent refiners extract proposal-aligned features from local points~\cite{Shi2019PointRCNN,Li2021LiDARRCNN,Sheng2021CT3D}, voxel features~\cite{Shi2020PVRCNN,Deng2021VoxelRCNN}, or BEV features~\cite{Yin2021CenterPoint}. Among cooperative methods that refine boxes using BEV features, mmCooper~\cite{Liu2025mmCooper} calibrates boxes received from collaborators, and CoGoal3D~\cite{Yang2026CoGoal3D} refines receiver-generated proposals with auxiliary point reconstruction during training. Other methods use local proposals to select point-level information at the sender. FPV-RCNN~\cite{Yuan2022FPVRCNN} transmits encoded keypoints for refinement, and CPPC~\cite{Ding2025CPPC} transmits point clusters for cooperative detection. CoopRefine uses boxes predicted at the receiver after fusion to re-encode retained ego and cooperative points separately and capture their geometric relationships.

\noindent \textbf{Spatiotemporal cooperative perception.}
SCOPE~\cite{Yang2023SCOPE} aggregates ego history and uses ego features to query collaborator features. What2comm and Select2Col use temporal cues to guide communication or fusion~\cite{Yang2023What2comm,Liu2024Select2Col}, and SparseAlign models temporal context with object queries~\cite{Yuan2025SparseAlign}. CoST and V2XPnP fuse features across agents and time~\cite{Tang2025CoST,Zhou2025V2XPnP}. Other methods compensate for communication delays through feature prediction or alignment~\cite{Lei2022SyncNet,Wang2025LRCP,Chen2026CATNet}, including flow-based approaches~\cite{Yu2023FFNet,Wei2023CoBEVFlow,Yang2023How2comm}. After temporal fusion, we use ego-guided retrieval from current-frame spatially fused features to add a gated residual.

\section{Method}
\label{sec:method}

\subsection{Overview}
Figure~\ref{fig:framework} shows CoopRefine's two stages. Each collaborator selects and compresses points under a complete-message budget $B$ per frame. After decoding, alignment to the ego frame, and detection preprocessing, the receiver retains ego and cooperative point sets $\mathcal P^e$ and $\mathcal P^c$. It spatially fuses their BEV features $F^e$ and $F^c$ into $F^s$, which EG-SEE enhances using historical context and ego-guided retrieval to produce $F^{st}$ for initial detection.

SCBR then uses each initial box $b_i$ to separately re-encode local points from both sources and combines their features with box-aligned $F^{st}$ and geometric descriptors to predict $b_i'$. All refinement inputs are retained at the receiver, requiring no additional communication. We omit the current-frame index $t$ except in historical features $F_{t-k}^s$.

\subsection{Scene-Level Initial Detection with EG-SEE}
\label{sec:egsee}
\begin{figure}[!t]
\centering
\includegraphics[width=\linewidth]{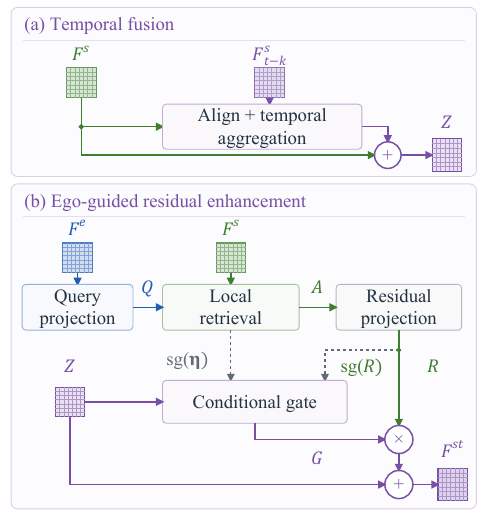}
\caption{EG-SEE (a) forms temporal context $Z$ from current and aligned historical features, then (b) uses ego-guided retrieval from current-frame spatially fused features and gated residual addition to produce $F^{st}$ for initial detection and SCBR. Dashed paths denote stop-gradient ($\operatorname{sg}$).}
\label{fig:egsee}
\end{figure}

A PointPillars-style encoder~\cite{Lang2019PointPillars} produces the per-agent BEV features for spatial fusion. EG-SEE supplements sparse current observations with historical context, then retrieves current local details under ego-feature guidance. These steps yield temporal output $Z$ (Figure~\ref{fig:egsee}a) and enhanced output $F^{st}$ (Figure~\ref{fig:egsee}b).

\noindent \textbf{Temporal fusion.}
To incorporate observations from earlier frames, we rigidly warp historical spatially fused BEV features $F_{t-k}^s$ ($k\geq1$) into the current ego frame using relative poses. A learned local offset, predicted from $F^s$, warped history, and elapsed time, compensates for motion. Current and compensated historical features then predict a candidate $C_k$ and a scalar weight map $w_k$ for each historical frame. The weights account for frame validity and resampled spatial support. Temporal fusion gives
\begin{equation}
Z=F^s+\phi_T\left(
\frac{\sum_k w_k\odot C_k}{\max(\sum_k w_k,\epsilon)}
\right),
\label{eq:temporal}
\end{equation}
where $\phi_T$ projects the historical aggregate, $\odot$ denotes elementwise multiplication, and $\epsilon>0$ stabilizes elementwise normalization. Historical features are cached spatial fusion outputs before EG-SEE enhancement.

\noindent \textbf{Ego-guided residual enhancement.}
Temporal aggregation may attenuate current local details. We retrieve them from $F^s$ using locally computed ego features $F^e$, which require no cross-agent alignment (Figure~\ref{fig:egsee}b). With projected query $Q=\phi_q(F^e)$, retrieval $A=\mathcal R(Q,F^s)$ uses deformable sampling~\cite{Zhu2021DeformableDETR}. It predicts multihead offsets and weights from $Q$ and $F^s$ and aggregates bilinear samples with normalized weights and valid spatial support. Subtracting the projection's zero-input response gives $R=\phi_R(A)-\phi_R(0)$, ensuring $R=0$ when $A=0$. A conditional gate controls its addition:
\begin{equation}
\begin{aligned}
G&=\mathcal G(Z,\operatorname{sg}(R),\operatorname{sg}(\boldsymbol\eta)),\\
F^{st}&=Z+G\odot R,
\end{aligned}
\label{eq:enhance}
\end{equation}
where the gate $\mathcal G$ uses temporal context $Z$, the retrieved residual, and sampling-support and feature-compatibility information $\boldsymbol\eta$; $\operatorname{sg}$ denotes stop-gradient. The detection head uses $F^{st}$ to predict initial boxes $\{b_i\}$, each parameterized as $b_i=(\mathbf c_i,\mathbf d_i,\theta_i)$ with center $\mathbf c_i$, dimensions $\mathbf d_i=(l_i,w_i,h_i)$, and yaw $\theta_i$. SCBR accesses the same enhanced features for refinement.

\subsection{Object-Level Box Refinement with SCBR}
\label{sec:scbr}
\begin{figure*}[!t]
\centering
\includegraphics[width=\textwidth]{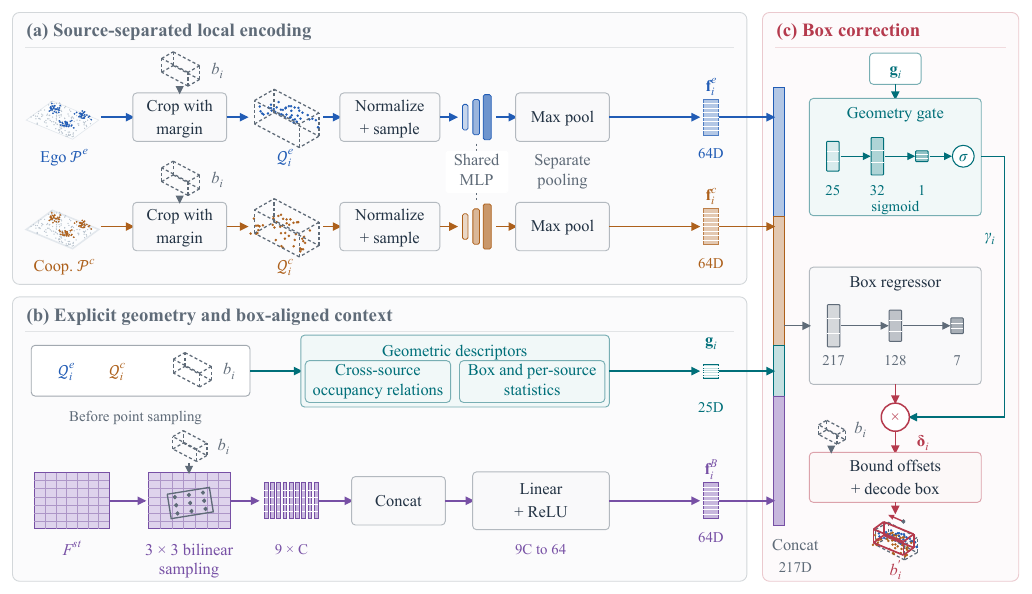}
\caption{SCBR combines (a) source-specific local point-cloud features and (b) explicit geometric descriptors and box-aligned BEV context for (c) geometry-gated box correction. A shared MLP encodes both sources, with separate pooling for each. Initial box $b_i$ guides local cropping, BEV sampling, and correction decoding. The descriptor $\mathbf g_i$ feeds both the box regressor and the geometry gate.}
\label{fig:scbr}
\end{figure*}

Scene-level aggregation can obscure local geometry, while pooling point sources together removes source identity. SCBR therefore encodes the two local point sets separately (Figure~\ref{fig:scbr}a), complements them with box-aligned BEV context and explicit geometric descriptors (Figure~\ref{fig:scbr}b), and predicts a geometry-gated correction (Figure~\ref{fig:scbr}c). The three information types provide local structure, scene and historical context, and cross-source geometric relationships.

\noindent \textbf{Source-separated local encoding.}
For each initial box $b_i$, we transform points into its local coordinate system~\cite{Shi2019PointRCNN} and crop the two sources separately (Figure~\ref{fig:scbr}a):
\begin{equation}
\begin{aligned}
\mathbf q_i(\mathbf p)&=R_z(-\theta_i)(\mathbf p-\mathbf c_i),\\
\mathcal Q_i^r&=\{\mathbf q_i(\mathbf p):\mathbf p\in\mathcal P^r,
\ |\mathbf q_i(\mathbf p)|\leq\mathbf d_i/2+\mathbf m\},
\end{aligned}
\label{eq:crop}
\end{equation}
where $r\in\{e,c\}$ indexes the ego source $\mathcal P^e$ and the cooperative source $\mathcal P^c$ formed by points from all collaborators. $R_z$ denotes rotation about the vertical axis, and the inequality is elementwise. The margin $\mathbf m$ retains points around the initial box to accommodate localization errors. We normalize local coordinates elementwise by $\max(\mathbf d_i,\epsilon_d)$, where $\epsilon_d>0$, and sample 96 points per source. Sampling uses evenly spaced indices in the local point array, repeating points when necessary; empty sources are zero-padded.

Let $\overline{\mathbf q}_{ij}^{\,r}$ be the normalized coordinates of sample $j$ and $v_{ij}^{\,r}\in\{0,1\}$ indicate a real point rather than empty-source padding. A shared $4\!\rightarrow\!32\!\rightarrow\!64$ point MLP $\phi_p$ encodes the samples, followed by separate pooling:
\begin{equation}
\mathbf f_i^r=\max_j\phi_p([\overline{\mathbf q}_{ij}^{\,r},v_{ij}^{\,r}]),
\qquad r\in\{e,c\},
\label{eq:source_encoding}
\end{equation}
where $[\cdot]$ denotes concatenation and $\max_j$ denotes channelwise max pooling~\cite{Qi2017PointNet}. The two 64-dimensional vectors are kept in a fixed ego/cooperative order. Shared parameters provide a common feature space, while separate pooling preserves source identity and lets the refinement head use complementary observations from the two viewpoints.

\noindent \textbf{Box-aligned BEV context.}
SCBR complements local geometry with scene and historical context from $F^{st}$ (Figure~\ref{fig:scbr}b). We bilinearly sample features~\cite{Yin2021CenterPoint} on a rotated $3\times3$ grid within $b_i$, concatenate them, and project them into $\mathbf f_i^B\in\mathbb R^{64}$. Both point and BEV features thus refer to the same box.

\noindent \textbf{Explicit geometric descriptors.}
Box-normalized encoding of fixed-size point samples does not explicitly retain absolute box scale or pre-sampling point counts. To complement the separately pooled point-cloud features with these statistics and cross-source spatial relationships, SCBR constructs a 25-dimensional descriptor $\mathbf g_i=[\mathbf a_i,\mathbf u_i^e,\mathbf u_i^c,\mathbf r_i]$ for each initial box (Figure~\ref{fig:scbr}b), where the five-dimensional $\mathbf a_i$ contains normalized box dimensions, ego-relative planar distance, and mean normalized source point count. Each eight-dimensional $\mathbf u_i^r$ contains the mean and standard deviation of normalized local coordinates, normalized point count, and a nonempty indicator. These statistics use all cropped points before the fixed-size sampling used by the point MLP.

The four-dimensional $\mathbf r_i$ describes cross-source occupancy relationships through a box-scaled two-dimensional expected shift, maximum occupancy similarity, and a joint nonempty-support indicator. These explicit geometric quantities inform both the box correction and its gate. The complete descriptor construction is provided in the supplementary material.

\noindent \textbf{Geometry-conditioned box correction.}
SCBR combines four inputs: ego local features $\mathbf f_i^e$, cooperative local features $\mathbf f_i^c$, BEV context $\mathbf f_i^B$, and geometric descriptors $\mathbf g_i$ (Figure~\ref{fig:scbr}c). A correction network predicts seven offsets, and a scalar gate conditions their magnitude on the explicit geometry:
\begin{equation}
\begin{aligned}
\gamma_i&=\sigma(\phi_g(\mathbf g_i)),\\
\boldsymbol\delta_i&=\gamma_i\phi_{\mathrm{ref}}
([\mathbf f_i^e,\mathbf f_i^c,\mathbf g_i,\mathbf f_i^B]),
\end{aligned}
\label{eq:refinement}
\end{equation}
where $\sigma$ is the sigmoid function, and $\phi_g$ and $\phi_{\mathrm{ref}}$ are the gate and correction networks. We split $\boldsymbol\delta_i$ into local center offsets $\boldsymbol\delta_i^c$, log-scale changes $\boldsymbol\delta_i^d$, and a yaw offset $\delta_i^\theta$. With $\operatorname{clip}_\tau(x)=\min(\max(x,-\tau),\tau)$, the refined box $b_i'=(\mathbf c_i',\mathbf d_i',\theta_i')$ is decoded relative to $b_i$:
\begin{equation}
\begin{aligned}
\mathbf c_i'&=\mathbf c_i+R_z(\theta_i)
[\mathbf d_i\odot\operatorname{clip}_{\tau_c}(\boldsymbol\delta_i^c)],\\
\mathbf d_i'&=\mathbf d_i\odot
\exp(\operatorname{clip}_{\tau_d}(\boldsymbol\delta_i^d)),\\
\theta_i'&=\theta_i+\operatorname{clip}_{\tau_\theta}(\delta_i^\theta).
\end{aligned}
\label{eq:decode}
\end{equation}
We use $(\tau_c,\tau_d,\tau_\theta)=(0.25,0.2,0.35)$ to bound the updates. SCBR retains the initial detection scores and changes only the box center, dimensions, and yaw. 

\subsection{Point Selection and Transmission}
\label{sec:sender}
Under budget $B$, the sender retains a sparse base set for scene coverage and learns to prioritize additional coarse-to-fine point groups using joint detection and refinement gain supervision.

Offline, we compress and reconstruct the retained baseline set and each candidate-augmented version, then use a frozen reference detector and SCBR to evaluate the reduction in normalized joint detection and refinement loss. This gain supervises a small MLP. Refinement losses share the baseline's initial boxes and ground-truth matches, with point and BEV features recomputed for each addition. The codec is frozen, and gradients do not pass through transmission.

At inference, predicted gain, a foreground prior, and estimated bit cost rank additions. Pretrained RENO~\cite{You2025RENO} encodes prefixes of this list, and the longest tested prefix within $B$ is transmitted. Gain evaluation and ground-truth matching are offline only. Supplementary material gives the supervision and allocation formulas.

\begin{table*}[!t]
\centering
\caption{BEV AP at IoU thresholds of 0.5 and 0.7 (\%). Bold and underlined values are the highest and second highest reported, respectively. $^{\dagger}$ Method paper. $^{\ddagger}$ CoLC evaluation~\cite{Han2026CoLC}. $^{\P}$ Synchronous evaluation in World4V2X~\cite{Wang2026World4V2X}, Table~1. Dashes indicate unavailable results.}
\label{tab:main}
\small
\setlength{\tabcolsep}{4pt}
\renewcommand{\arraystretch}{0.90}
\setlength{\aboverulesep}{0.35ex}
\setlength{\belowrulesep}{0.40ex}
\begin{tabular*}{\textwidth}{@{\extracolsep{\fill}}lrrrrrr@{\hspace{5pt}}}
\toprule
Method & \multicolumn{2}{c}{OPV2V} & \multicolumn{2}{c}{DAIR-V2X} & \multicolumn{2}{c}{V2XSet}\\
\cmidrule(lr){2-3}\cmidrule(lr){4-5}\cmidrule(l){6-7}
 & AP@0.5 & AP@0.7 & AP@0.5 & AP@0.7 & AP@0.5 & AP@0.7\\
\midrule
Early Fusion~\cite{Chen2019Cooper} & 96.13 & 90.69\rlap{$^{\ddagger}$} & 76.51 & 63.83\rlap{$^{\ddagger}$} & 94.59 & 88.00\rlap{$^{\ddagger}$}\\
DiscoNet~\cite{Li2021DiscoNet} & 93.45 & 82.95\rlap{$^{\ddagger}$} & 73.21 & 57.38\rlap{$^{\ddagger}$} & 86.28 & 71.03\rlap{$^{\ddagger}$}\\
V2X-ViT~\cite{Xu2022V2XViT} & 95.01 & 85.84\rlap{$^{\ddagger}$} & 70.62 & 54.02\rlap{$^{\ddagger}$} & 91.56 & 79.44\\
Where2comm (CoLC evaluation)~\cite{Hu2022Where2comm,Han2026CoLC}
 & 95.10 & 88.48 & 76.70 & 61.96 & 90.68 & 80.48\\
SCOPE~\cite{Yang2023SCOPE} & 89.71 & 80.62\rlap{$^{\dagger}$} & 65.18 & 49.89\rlap{$^{\dagger}$} & 90.80 & 82.05\\
CPPC~\cite{Ding2025CPPC} & 94.60 & 93.10\rlap{$^{\dagger}$} & 76.89 & 69.39\rlap{$^{\dagger}$} & 92.83 & 89.55\rlap{$^{\dagger}$}\\
CoSDH~\cite{Xu2025CoSDH} & 95.60 & 91.91 & 79.38 & 65.36 & 91.65 & 81.51\rlap{$^{\ddagger}$}\\
CoST~\cite{Tang2025CoST} & 93.40 & 88.90\rlap{$^{\P}$} & 61.40 & 47.30\rlap{$^{\dagger}$} & 91.50 & 81.40\rlap{$^{\dagger}$}\\
InfoCom~\cite{Wei2026InfoCom} & 96.49 & 92.05 & 77.89 & 63.85\rlap{$^{\dagger}$} & 92.72 & 84.85\\
FadeLead~\cite{Wu2026FadeLead} & 94.15 & 88.15 & 79.97 & 66.20 & -- & --\\
CoLC (100\% LiDAR)~\cite{Han2026CoLC} & \underline{96.88} & 92.93 & 76.71 & 62.17 & \textbf{95.97} & \underline{89.81}\\
CoGoal3D~\cite{Yang2026CoGoal3D} & -- & -- & \textbf{81.75} & \underline{72.16}\rlap{$^{\dagger}$} & -- & --\\
\midrule
CoopRefine (RAW receiver) & \textbf{97.26} & \textbf{95.08} & \underline{81.60} & \textbf{72.36} & \underline{95.32} & \textbf{90.67}\\
CoopRefine (joint utility sender, 80-kbit cap) & \underline{96.88} & \underline{94.53} & 80.09 & 71.14 & 91.99 & 86.12\\
\bottomrule
\end{tabular*}
\end{table*}

\begin{figure*}[!t]
\centering
\includegraphics[width=0.92\textwidth]{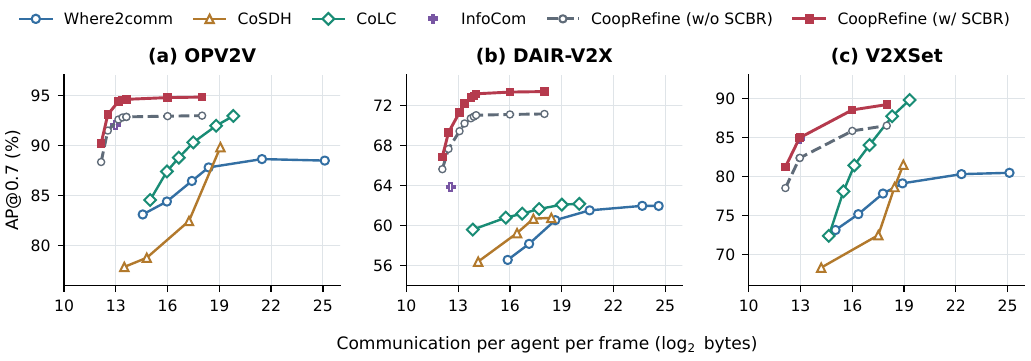}
\caption{BEV AP@0.7 versus communication ($\log_2$ bytes/agent/frame). The two CoopRefine variants use identical messages and initial detector weights at each rate. Gray shows initial detection and red shows refinement with SCBR. Published points are from CoLC~\cite{Han2026CoLC} (supplementary Table~11) and InfoCom~\cite{Wei2026InfoCom} (Table~1), using their source protocols.}
\label{fig:rate_accuracy}
\end{figure*}

\subsection{Refinement Supervision}
\label{sec:training}
With the first-stage detector and EG-SEE frozen, we train SCBR with a geometry-only auxiliary head and a quality-weighted regularized loss to strengthen point-feature learning and discourage over-correction of accurate initial boxes. SCBR is trained on receiver predictions and perturbed ground-truth boxes. Each candidate is matched to the ground-truth box with the highest BEV IoU $q_i$, and candidates with $q_i\geq0.35$ are retained. The target $\mathbf y_i$ contains center displacements in the initial-box frame normalized by box dimensions, log dimension ratios, and yaw differences wrapped to $[-\pi/2,\pi/2)$.

To provide the point encoder and gate with localization supervision independent of the BEV branch, we add a geometry-only auxiliary head using $[\mathbf f_i^e,\mathbf f_i^c,\mathbf g_i]$. It shares the point encoder and gate with the full correction head. For each head $a\in\{\mathrm{geo},\mathrm{full}\}$, we optimize
\begin{equation}
\begin{aligned}
\mathcal L_{\mathrm{ref}}^a
={}&\frac1N\sum_i w(q_i)
\ell_{\mathrm{SL1}}(\boldsymbol\delta_i^a,\mathbf y_i)\\
&+\frac1N\sum_i
\bigl(\lambda_s\mathbf{1}[q_i\geq0.7]+\lambda_r\bigr)
\frac{\|\boldsymbol\delta_i^a\|_2^2}{7},
\end{aligned}
\label{eq:ref_loss}
\end{equation}
and sum the two losses, where $N$ is the number of retained matched candidates, $\boldsymbol\delta_i^a$ is the gated correction, $\ell_{\mathrm{SL1}}$ is Smooth L1~\cite{Girshick2015FastRCNN} averaged over seven coordinates, and $\mathbf{1}[\cdot]$ is the indicator function. We use $w(q)=0.5+2\exp(-((q-0.62)/0.18)^2)$ and $(\lambda_s,\lambda_r)=(0.30,0.01)$. The weighting emphasizes intermediate-quality candidates, while the regularization discourages large updates, with an additional penalty for high-IoU boxes. Losses are applied before the decoding clips, and zero-initialized regression output layers make SCBR initially preserve the input boxes. At inference, SCBR uses only the full head and refines boxes predicted by the receiver.

\section{Experiments}
\label{sec:experiments}

\subsection{Experimental Setup}
We evaluate on simulated OPV2V~\cite{Xu2022OPV2V} and V2XSet~\cite{Xu2022V2XViT} and real-world DAIR-V2X~\cite{Yu2022DAIRV2X}, reporting BEV average precision (AP) at intersection-over-union (IoU) thresholds of 0.5 and 0.7. Our main-table evaluations use global confidence sorting and causal history. The paired rate sweep holds the inputs, evaluated frames, ground-truth population, initial boxes, and confidence scores fixed to isolate localization changes.

We distinguish uncompressed point-cloud input (RAW), which isolates receiver behavior, from budgeted transmission. Communication is the average complete-message size per unique cooperative-agent/frame stream, including causal-history inputs, redundancy, and framing overhead. We report kbit and plot $\log_2$ bytes; nominal budgets are message-size caps. Ego observations remain local.

\noindent \textbf{Implementation details.}
Temporal fusion aggregates spatially fused BEV features from the current frame and two historical frames ($k=1,2$). We first train temporal fusion with a pretrained detector fixed, then freeze both to train the ego-guided retrieval and gated residual branch with the detection objective. Finally, we fix the detector and EG-SEE and train SCBR.

\subsection{Overall Performance and Communication Trade-off}
\label{sec:main_comparison}
Table~\ref{tab:main} combines globally sorted checkpoint re-evaluations with published results. Protocols differ, including CoGoal3D's DAIR-V2X validation split~\cite{Yang2026CoGoal3D} and InfoCom's supplemented annotations~\cite{Wei2026InfoCom,Lu2023CoAlign} (Supplementary Section~D). Paired comparisons isolate refinement gains.

\noindent \textbf{Accuracy--communication trade-off.}
Figure~\ref{fig:rate_accuracy} compares initial detection and SCBR at the same measured communication cost. At the 80-kbit message cap, SCBR improves BEV AP@0.7 by 1.785, 1.873, and 2.591 percentage points on OPV2V, DAIR-V2X, and V2XSet, respectively. The corresponding mean message sizes are 72.737, 69.245, and 63.203~kbit.

\subsection{Analysis of SCBR}
\begin{table}[!t]
\centering
\caption{SCBR input ablations under RAW input. We report globally sorted BEV AP@0.7 (\%). Each ablation changes only SCBR inputs, with trained weights, initial boxes, and confidence scores held fixed.}
\label{tab:scbr}
\small
\setlength{\tabcolsep}{3pt}
\begin{tabular}{lrrr}
\toprule
Configuration & OPV2V & DAIR-V2X & V2XSet\\
\midrule
Initial detection & 93.384 & 70.032 & 87.264\\
\textbf{Full SCBR} & \textbf{95.084} & \textbf{72.365} & \textbf{90.673}\\
\midrule
No ego points & 94.913 & 67.364 & 89.153\\
No cooperative points & 93.866 & 71.185 & 88.370\\
No local point inputs & 93.138 & 69.513 & 87.263\\
No BEV context & 94.790 & 72.062 & 89.522\\
\bottomrule
\end{tabular}
\end{table}

\noindent \textbf{Source-specific points and BEV context.}
Under RAW input, SCBR improves AP@0.7 over initial detection by 1.700, 2.333, and 3.409 percentage points on OPV2V, DAIR-V2X, and V2XSet, respectively (Table~\ref{tab:scbr}). Removing either local point source from SCBR reduces performance. Removing both brings AP@0.7 back to or below the initial-detection level. BEV context provides complementary information: removing it reduces AP@0.7 by 0.294, 0.303, and 1.151 points. These results support combining fine-grained local geometry with spatiotemporal BEV context.

\noindent \textbf{Source separation and correction mechanisms.}
Table~\ref{tab:scbr_retrained} compares SCBR design variants in a separate evaluation. The source-separated design allocates 96 sample slots to each source. The merged control samples from the union and separately pools two interleaved groups of 96 slots. With cross-source occupancy features disabled in both variants, the separated variant outperforms the merged variant by 0.441, 0.440, and 0.358 BEV AP@0.7 percentage points on OPV2V, DAIR-V2X, and V2XSet, respectively. Full SCBR exceeds the merged control by 0.861, 1.040, and 1.304 points, respectively.

\begin{table}[!htbp]
\centering
\caption{SCBR design ablations (BEV AP@0.7, \%). \emph{No cross cues} zeros the four cross-source occupancy features in the geometric descriptor. Removing BEV retains point features and descriptors. Box attributes are the initial box dimensions and distance from the ego agent. The fixed gate uses $\sigma(-3)\approx0.047$.}
\label{tab:scbr_retrained}
\small
\setlength{\tabcolsep}{3pt}
\begin{tabular}{lrrr}
\toprule
Configuration & OPV2V & DAIR-V2X & V2XSet\\
\midrule
Initial detection & 92.446 & 69.924 & 87.367\\
\textbf{Full SCBR} & \textbf{95.084} & \textbf{72.365} & \textbf{91.673}\\
Merged, no cross cues & 94.223 & 71.325 & 90.369\\
Separated, no cross cues & 94.664 & 71.765 & 90.727\\
No BEV context & 94.183 & 71.874 & 91.320\\
BEV + box attributes & 93.143 & 70.214 & 87.813\\
Fixed gate & 93.984 & 71.258 & 89.773\\
\bottomrule
\end{tabular}
\end{table}

\noindent \textbf{Direct localization improvement.}
Under RAW input, we greedily match initial detections to ground truth at a BEV IoU threshold of 0.5 and evaluate the same box pairs after refinement (Table~\ref{tab:localization}). SCBR reduces mean center error by 16.4\%, 8.9\%, and 12.6\% on OPV2V, DAIR-V2X, and V2XSet, respectively, while increasing mean BEV IoU. In the paired reference sweep at the 80-kbit cap, 501, 693, and 1,263 fixed pairs reach IoU $\geq 0.7$ from below, compared with 27, 191, and 139 that fall below the threshold, respectively.

\begin{table}[!htbp]
\centering
\caption{Localization under RAW input on initial detection--ground truth pairs matched at BEV IoU $\geq 0.5$. Each pair is held fixed. Values show initial detection $\rightarrow$ SCBR.}
\label{tab:localization}
\small
\setlength{\tabcolsep}{3pt}
\begin{tabular}{lccc}
\toprule
Dataset & Pairs & Center error (m) $\downarrow$ & BEV IoU $\uparrow$\\
\midrule
OPV2V & 31,933 & $0.1363\rightarrow0.1140$ & $0.8876\rightarrow0.9055$\\
DAIR-V2X & 24,433 & $0.2107\rightarrow0.1920$ & $0.8225\rightarrow0.8349$\\
V2XSet & 52,256 & $0.1603\rightarrow0.1402$ & $0.8601\rightarrow0.8797$\\
\bottomrule
\end{tabular}
\end{table}

\subsection{Supporting Components}
\noindent \textbf{Ego-guided representation enhancement.}
Relative to current-frame spatial fusion, adding historical features through temporal fusion improves initial-detection BEV AP@0.7 by 0.61, 0.75, and 0.66 percentage points on OPV2V, DAIR-V2X, and V2XSet, respectively. Table~\ref{tab:egsee_ablation} isolates the ego-guided residual stage of EG-SEE with the backbone and temporal fusion fixed. Compared with temporal fusion alone, full EG-SEE improves initial-detection BEV AP@0.7 by 1.963, 1.723, and 1.801 percentage points on OPV2V, DAIR-V2X, and V2XSet, respectively. Learned offsets and weights outperform fixed-center retrieval with uniform weights. Using ego features for the query and conditioning the residual gate on the temporal representation each further improve initial-detection AP.

\begin{table}[!htbp]
\centering
\caption{EG-SEE residual ablations on RAW input. We report globally sorted initial-detection BEV AP@0.7 (\%).}
\label{tab:egsee_ablation}
\small
\setlength{\tabcolsep}{3pt}
\begin{tabular}{lrrr}
\toprule
Configuration & OPV2V & DAIR-V2X & V2XSet\\
\midrule
Temporal fusion only ($Z$) & 91.421 & 68.310 & 85.463\\
Fixed-center, uniform weights & 92.781 & 69.847 & 86.845\\
Without $Z$ as gate input & 93.287 & 69.990 & 87.216\\
Query from $F^s$ & 93.270 & 69.852 & 87.159\\
Query from $Z$ & 93.280 & 69.875 & 87.183\\
\textbf{Full EG-SEE} & \textbf{93.384} & \textbf{70.033} & \textbf{87.264}\\
\bottomrule
\end{tabular}
\end{table}

\noindent \textbf{Joint utility-supervised transmission.}
In a separate V2XSet sender comparison, detection-only and joint supervision achieve 85.103 and 85.221 BEV AP@0.7 after SCBR, respectively. Supplementary Table~S1 reports these results.

\subsection{Robustness and Qualitative Results}
\begin{figure}[!htbp]
  \centering
  \includegraphics[width=\columnwidth]{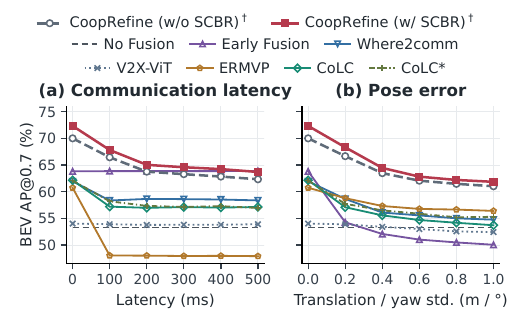}
  \caption{DAIR-V2X robustness to (a) simulated communication latency and (b) pose noise. For each CoopRefine curve ($^\dagger$), the plotted AP adds the change measured from zero perturbation on the same 1,582 frames to its clean RAW baseline (70.03 without SCBR and 72.36 with SCBR). Reference curves come from CoLC~\cite{Han2026CoLC} (supplementary Tables~16 and~20).}
  \label{fig:dair_robustness}
\end{figure}

\noindent \textbf{Communication delay and pose errors.}
Communication latency and pose errors can misalign collaborative observations~\cite{Lei2022SyncNet,Lu2023CoAlign}. We evaluate both perturbations on 1,582 DAIR-V2X frames with RAW input. Delay is simulated using earlier infrastructure observations from the same scene; pose perturbations add zero-mean Gaussian noise to planar translation and yaw. Figure~\ref{fig:dair_robustness} anchors the CoopRefine curves to the clean RAW scores. Direct comparisons on the 1,582-frame subset show SCBR gains of 1.25--1.37 AP@0.7 points at delays of 100--500~ms and 0.74--1.67 points at nonzero pose noise levels. Published reference curves use CoLC's DAIR-V2X results~\cite{Han2026CoLC} under their source protocol.

\noindent \textbf{Receiver computation.}
On V2XSet at 63.203~kbit, initial detection takes 139.75~ms per frame on average and SCBR adds 77.04~ms (batch size one, RTX 5880 Ada). These timings cover receiver model computation. Sender selection and prefix encoding, decoding, and transport fall outside this profile.

\begin{figure}[!htbp]
\centering
\includegraphics[width=\columnwidth]{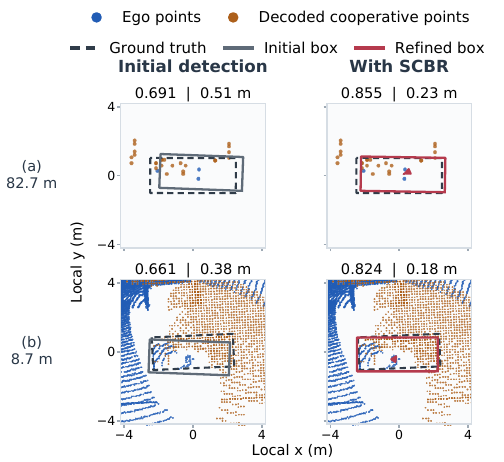}
\caption{OPV2V box refinement at an 80-kbit message cap. Each row shows the same target and point-cloud inputs before (left) and after (right) SCBR. Labels give BEV IoU, center error (m), and target distance from the ego agent. Arrows show the shift of the box center.}
\label{fig:qualitative}
\end{figure}

\noindent \textbf{Qualitative comparison.}
Figure~\ref{fig:qualitative} shows two OPV2V examples with the joint utility-supervised sender at an 80-kbit cap per cooperative agent and frame. For the target 82.7~m from the ego agent in (a), SCBR reduces center error from 0.51~m to 0.23~m and increases BEV IoU from 0.691 to 0.855. In (b), ego and cooperative points cover complementary regions around the target 8.7~m from the ego agent, and the refined box more closely matches the ground truth.

\section{Conclusion}
\label{sec:conclusion}
We presented CoopRefine, which uses the same ego and cooperative point clouds for scene-level initial detection and object-level box refinement. EG-SEE enhances the BEV representation used to predict the initial boxes. Guided by these boxes, SCBR separately re-encodes local points from each source and combines the resulting geometric features with spatiotemporal BEV features and explicit geometric descriptors. In the paired rate sweep, SCBR improves BEV AP@0.7 by 1.8--2.6 percentage points on OPV2V, DAIR-V2X, and V2XSet at an 80-kbit message cap without additional communication.

\section*{LLM Usage Statement}
OpenAI ChatGPT and Codex assisted with grammar checking, language polishing and analysis of this manuscript. The authors take full responsibility for the experimental results and scientific claims.

{\small
\bibliographystyle{unsrt}
\bibliography{main}

\begin{thebibliography}{10}

\bibitem{Xu2022V2XViT}
Runsheng Xu, Hao Xiang, Zhengzhong Tu, Xin Xia, Ming-Hsuan Yang, and Jiaqi Ma.
\newblock {V2X-ViT}: Vehicle-to-everything cooperative perception with vision transformer.
\newblock In {\em European Conference on Computer Vision}, pages 107--124, 2022.

\bibitem{Bai2024CooperativeSurvey}
Zhengwei Bai, Guoyuan Wu, Matthew~J. Barth, Yongkang Liu, Emrah~Akin Sisbot, Kentaro Oguchi, and Zhitong Huang.
\newblock A survey and framework of cooperative perception: From heterogeneous singleton to hierarchical cooperation.
\newblock {\em IEEE Transactions on Intelligent Transportation Systems}, 25(11):15191--15209, 2024.

\bibitem{Xu2022OPV2V}
Runsheng Xu, Hao Xiang, Xin Xia, Xu~Han, Jinlong Li, and Jiaqi Ma.
\newblock {OPV2V}: An open benchmark dataset and fusion pipeline for perception with vehicle-to-vehicle communication.
\newblock In {\em 2022 International Conference on Robotics and Automation}, pages 2583--2589, 2022.

\bibitem{Yu2022DAIRV2X}
Haibao Yu, Yizhen Luo, Mao Shu, Yiyi Huo, Zebang Yang, Yifeng Shi, Zhenglong Guo, Hanyu Li, Xing Hu, Jirui Yuan, and Zaiqing Nie.
\newblock {DAIR-V2X}: A large-scale dataset for vehicle-infrastructure cooperative {3D} object detection.
\newblock In {\em Proceedings of the IEEE/CVF Conference on Computer Vision and Pattern Recognition (CVPR)}, pages 21361--21370, 2022.

\bibitem{Xu2023V2V4Real}
Runsheng Xu, Xin Xia, Jinlong Li, Hanzhao Li, Shuo Zhang, Zhengzhong Tu, Zonglin Meng, Hao Xiang, Xiaoyu Dong, Rui Song, Hongkai Yu, Bolei Zhou, and Jiaqi Ma.
\newblock V2v4real: A real-world large-scale dataset for vehicle-to-vehicle cooperative perception.
\newblock In {\em Proceedings of the IEEE/CVF Conference on Computer Vision and Pattern Recognition (CVPR)}, pages 13712--13722, 2023.

\bibitem{Zimmer2024TUMTraf}
Walter Zimmer, Gerhard~Arya Wardana, Suren Sritharan, Xingcheng Zhou, Rui Song, and Alois~C. Knoll.
\newblock {TUMTraf} {V2X} cooperative perception dataset.
\newblock In {\em Proceedings of the IEEE/CVF Conference on Computer Vision and Pattern Recognition (CVPR)}, pages 22668--22677, 2024.

\bibitem{Chen2019Cooper}
Qi~Chen, Sihai Tang, Qing Yang, and Song Fu.
\newblock {Cooper}: Cooperative perception for connected autonomous vehicles based on {3D} point clouds.
\newblock In {\em IEEE International Conference on Distributed Computing Systems}, pages 514--524, 2019.

\bibitem{Arnold2022Infrastructure}
Eduardo Arnold, Mehrdad Dianati, Robert de~Temple, and Saber Fallah.
\newblock Cooperative perception for {3D} object detection in driving scenarios using infrastructure sensors.
\newblock {\em IEEE Transactions on Intelligent Transportation Systems}, 23(3):1852--1864, 2022.

\bibitem{Zhang2021EMP}
Xumiao Zhang, Anlan Zhang, Jiachen Sun, Xiao Zhu, Y.~Ethan Guo, Feng Qian, and Z.~Morley Mao.
\newblock {EMP}: Edge-assisted multi-vehicle perception.
\newblock In {\em Proceedings of the 27th Annual International Conference on Mobile Computing and Networking}, pages 545--558, 2021.

\bibitem{Khan2024VRF}
Kaleem~Nawaz Khan, Ali Khalid, Yash Turkar, Karthik Dantu, and Fawad Ahmad.
\newblock {VRF}: Vehicle road-side point cloud fusion.
\newblock In {\em Proceedings of the 22nd Annual International Conference on Mobile Systems, Applications and Services}, pages 547--560, 2024.

\bibitem{Han2026CoLC}
Yushan Han, Hui Zhang, Qiming Xia, Yi~Jin, and Yidong Li.
\newblock {CoLC}: Communication-efficient collaborative perception with {LiDAR} completion.
\newblock In {\em Proceedings of the IEEE/CVF Conference on Computer Vision and Pattern Recognition (CVPR)}, pages 2983--2992, 2026.

\bibitem{Wang2020V2VNet}
Tsun-Hsuan Wang, Sivabalan Manivasagam, Ming Liang, Bin Yang, Wenyuan Zeng, and Raquel Urtasun.
\newblock {V2VNet}: Vehicle-to-vehicle communication for joint perception and prediction.
\newblock In {\em European Conference on Computer Vision}, pages 605--621, 2020.

\bibitem{Li2021DiscoNet}
Yiming Li, Shunli Ren, Pengxiang Wu, Siheng Chen, Chen Feng, and Wenjun Zhang.
\newblock Learning distilled collaboration graph for multi-agent perception.
\newblock In {\em Advances in Neural Information Processing Systems}, volume~34, pages 29541--29552, 2021.

\bibitem{Qiao2023AdaptiveFusion}
Donghao Qiao and Farhana Zulkernine.
\newblock Adaptive feature fusion for cooperative perception using {LiDAR} point clouds.
\newblock In {\em Proceedings of the IEEE/CVF Winter Conference on Applications of Computer Vision (WACV)}, pages 1186--1195, 2023.

\bibitem{Xu2023CoBEVT}
Runsheng Xu, Zhengzhong Tu, Hao Xiang, Wei Shao, Bolei Zhou, and Jiaqi Ma.
\newblock {CoBEVT}: Cooperative bird's eye view semantic segmentation with sparse transformers.
\newblock In {\em Proceedings of The 6th Conference on Robot Learning}, volume 205 of {\em Proceedings of Machine Learning Research}, pages 989--1000, 2023.

\bibitem{Shi2022VIPS}
Shuyao Shi, Jiahe Cui, Zhehao Jiang, Zhenyu Yan, Guoliang Xing, Jianwei Niu, and Zhenchao Ouyang.
\newblock {VIPS}: Real-time perception fusion for infrastructure-assisted autonomous driving.
\newblock In {\em Proceedings of the 28th Annual International Conference on Mobile Computing and Networking}, pages 133--146, 2022.

\bibitem{Xu2023MAPF}
Runsheng Xu, Weizhe Chen, Hao Xiang, Xin Xia, Lantao Liu, and Jiaqi Ma.
\newblock Model-agnostic multi-agent perception framework.
\newblock In {\em IEEE International Conference on Robotics and Automation}, pages 1471--1478, 2023.

\bibitem{Liu2025mmCooper}
Bingyi Liu, Jian Teng, Hongfei Xue, Enshu Wang, Chuanhui Zhu, Pu~Wang, and Libing Wu.
\newblock {mmCooper}: A multi-agent multi-stage communication-efficient and collaboration-robust cooperative perception framework.
\newblock In {\em Proceedings of the IEEE/CVF International Conference on Computer Vision (ICCV)}, pages 28396--28406, 2025.

\bibitem{Xu2025CoSDH}
Junhao Xu, Yanan Zhang, Zhi Cai, and Di~Huang.
\newblock {CoSDH}: Communication-efficient collaborative perception via supply-demand awareness and intermediate-late hybridization.
\newblock In {\em Proceedings of the IEEE/CVF Conference on Computer Vision and Pattern Recognition (CVPR)}, pages 6834--6843, 2025.

\bibitem{Qiu2022AutoCast}
Hang Qiu, Po-Han Huang, Namo Asavisanu, Xiaochen Liu, Konstantinos Psounis, and Ramesh Govindan.
\newblock {AutoCast}: Scalable infrastructure-less cooperative perception for distributed collaborative driving.
\newblock In {\em Proceedings of the 20th Annual International Conference on Mobile Systems, Applications and Services}, pages 128--141, 2022.

\bibitem{You2025RENO}
Kang You, Tong Chen, Dandan Ding, M.~Salman Asif, and Zhan Ma.
\newblock {RENO}: Real-time neural compression for {3D} {LiDAR} point clouds.
\newblock In {\em Proceedings of the IEEE/CVF Conference on Computer Vision and Pattern Recognition (CVPR)}, pages 22172--22181, 2025.

\bibitem{Shi2020PVRCNN}
Shaoshuai Shi, Chaoxu Guo, Li~Jiang, Zhe Wang, Jianping Shi, Xiaogang Wang, and Hongsheng Li.
\newblock {PV-RCNN}: Point-voxel feature set abstraction for {3D} object detection.
\newblock In {\em Proceedings of the IEEE/CVF Conference on Computer Vision and Pattern Recognition (CVPR)}, pages 10529--10538, 2020.

\bibitem{Li2021LiDARRCNN}
Zhichao Li, Feng Wang, and Naiyan Wang.
\newblock {LiDAR R-CNN}: An efficient and universal {3D} object detector.
\newblock In {\em Proceedings of the IEEE/CVF Conference on Computer Vision and Pattern Recognition (CVPR)}, pages 7546--7555, 2021.

\bibitem{Sheng2021CT3D}
Hualian Sheng, Sijia Cai, Yuan Liu, Bing Deng, Jianqiang Huang, Xian-Sheng Hua, and Min-Jian Zhao.
\newblock Improving {3D} object detection with channel-wise transformer.
\newblock In {\em Proceedings of the IEEE/CVF International Conference on Computer Vision (ICCV)}, pages 2743--2752, 2021.

\bibitem{Shi2019PointRCNN}
Shaoshuai Shi, Xiaogang Wang, and Hongsheng Li.
\newblock {PointRCNN}: {3D} object proposal generation and detection from point cloud.
\newblock In {\em Proceedings of the IEEE/CVF Conference on Computer Vision and Pattern Recognition (CVPR)}, pages 770--779, 2019.

\bibitem{Chen2019FCooper}
Qi~Chen, Xu~Ma, Sihai Tang, Jingda Guo, Qing Yang, and Song Fu.
\newblock {F-Cooper}: Feature based cooperative perception for autonomous vehicle edge computing system using {3D} point clouds.
\newblock In {\em Proceedings of the 4th ACM/IEEE Symposium on Edge Computing}, pages 88--100, 2019.

\bibitem{Hu2022Where2comm}
Yue Hu, Shaoheng Fang, Zixing Lei, Yiqi Zhong, and Siheng Chen.
\newblock {Where2comm}: Communication-efficient collaborative perception via spatial confidence maps.
\newblock In {\em Advances in Neural Information Processing Systems}, volume~35, pages 4874--4886, 2022.

\bibitem{Zhang2024ERMVP}
Jingyu Zhang, Kun Yang, Yilei Wang, Hanqi Wang, Peng Sun, and Liang Song.
\newblock {ERMVP}: Communication-efficient and collaboration-robust multi-vehicle perception in challenging environments.
\newblock In {\em Proceedings of the IEEE/CVF Conference on Computer Vision and Pattern Recognition (CVPR)}, pages 12575--12584, 2024.

\bibitem{Wu2026FadeLead}
Yuheng Wu, Xiangbo Gao, Quang Tau, Zhengzhong Tu, and Dongman Lee.
\newblock Background fades, foreground leads: Curriculum-guided background pruning for efficient foreground-centric collaborative perception.
\newblock In {\em IEEE International Conference on Robotics and Automation}, pages 424--431, 2026.

\bibitem{Wei2026InfoCom}
Quanmin Wei, Penglin Dai, Wei Li, Bingyi Liu, and Xiao Wu.
\newblock {InfoCom}: Kilobyte-scale communication-efficient collaborative perception with information bottleneck.
\newblock In {\em Proceedings of the AAAI Conference on Artificial Intelligence}, volume~40, pages 29731--29739, 2026.

\bibitem{Xu2025INSTINCT}
Yunjiang Xu, Lingzhi Li, Jin Wang, Yupeng Ouyang, and Benyuan Yang.
\newblock {INSTINCT}: Instance-level interaction architecture for query-based collaborative perception.
\newblock In {\em Proceedings of the IEEE/CVF International Conference on Computer Vision (ICCV)}, pages 25464--25473, 2025.

\bibitem{Wang2023SparsePCGC}
Jianqiang Wang, Dandan Ding, Zhu Li, Xiaoxing Feng, Chuntong Cao, and Zhan Ma.
\newblock Sparse tensor-based multiscale representation for point cloud geometry compression.
\newblock {\em IEEE Transactions on Pattern Analysis and Machine Intelligence}, 45(7):9055--9071, 2023.

\bibitem{Deng2021VoxelRCNN}
Jiajun Deng, Shaoshuai Shi, Peiwei Li, Wengang Zhou, Yanyong Zhang, and Houqiang Li.
\newblock {Voxel R-CNN}: Towards high performance voxel-based {3D} object detection.
\newblock In {\em AAAI Conference on Artificial Intelligence}, volume~35, pages 1201--1209, 2021.

\bibitem{Yin2021CenterPoint}
Tianwei Yin, Xingyi Zhou, and Philipp Kr{\"a}henb{\"u}hl.
\newblock Center-based {3D} object detection and tracking.
\newblock In {\em Proceedings of the IEEE/CVF Conference on Computer Vision and Pattern Recognition (CVPR)}, pages 11784--11793, 2021.

\bibitem{Yang2026CoGoal3D}
Zhihao Yang, Zhiyu Xiang, Peng Xu, Tianyu Pu, Kai Wang, Eryun Liu, Dongping Zhang, and Yong Ding.
\newblock {CoGoal3D}: Collaborative {3D} object detection with {3D}-aware fusion and refinement.
\newblock In {\em European Conference on Computer Vision}, pages 562--578, 2026.

\bibitem{Yuan2022FPVRCNN}
Yunshuang Yuan, Hao Cheng, and Monika Sester.
\newblock Keypoints-based deep feature fusion for cooperative vehicle detection of autonomous driving.
\newblock {\em IEEE Robotics and Automation Letters}, 7(2):3054--3061, 2022.

\bibitem{Ding2025CPPC}
Zihan Ding, Jiahui Fu, Si~Liu, Hongyu Li, Siheng Chen, Hongsheng Li, Shifeng Zhang, and Xu~Zhou.
\newblock Point cluster: A compact message unit for communication-efficient collaborative perception.
\newblock In {\em International Conference on Learning Representations}, 2025.

\bibitem{Yang2023SCOPE}
Kun Yang, Dingkang Yang, Jingyu Zhang, Mingcheng Li, Yang Liu, Jing Liu, Hanqi Wang, Peng Sun, and Liang Song.
\newblock Spatio-temporal domain awareness for multi-agent collaborative perception.
\newblock In {\em Proceedings of the IEEE/CVF International Conference on Computer Vision (ICCV)}, pages 23383--23392, 2023.

\bibitem{Yang2023What2comm}
Kun Yang, Dingkang Yang, Jingyu Zhang, Hanqi Wang, Peng Sun, and Liang Song.
\newblock {What2comm}: Towards communication-efficient collaborative perception via feature decoupling.
\newblock In {\em Proceedings of the 31st ACM International Conference on Multimedia}, pages 7686--7695, 2023.

\bibitem{Liu2024Select2Col}
Yuntao Liu, Qian Huang, Rongpeng Li, Xianfu Chen, Zhifeng Zhao, Shuyuan Zhao, Yongdong Zhu, and Honggang Zhang.
\newblock {Select2Col}: Leveraging spatial-temporal importance of semantic information for efficient collaborative perception.
\newblock {\em IEEE Transactions on Vehicular Technology}, 73(9):12556--12569, 2024.

\bibitem{Yuan2025SparseAlign}
Yunshuang Yuan, Yan Xia, Daniel Cremers, and Monika Sester.
\newblock {SparseAlign}: a fully sparse framework for cooperative object detection.
\newblock In {\em Proceedings of the IEEE/CVF Conference on Computer Vision and Pattern Recognition (CVPR)}, pages 22296--22305, 2025.

\bibitem{Tang2025CoST}
Zongheng Tang, Yi~Liu, Yifan Sun, Yulu Gao, Jinyu Chen, Runsheng Xu, and Si~Liu.
\newblock {CoST}: Efficient collaborative perception from unified spatiotemporal perspective.
\newblock In {\em Proceedings of the IEEE/CVF International Conference on Computer Vision (ICCV)}, pages 1120--1129, 2025.

\bibitem{Zhou2025V2XPnP}
Zewei Zhou, Hao Xiang, Zhaoliang Zheng, Seth~Z. Zhao, Mingyue Lei, Yun Zhang, Tianhui Cai, Xinyi Liu, Johnson Liu, Maheswari Bajji, Xin Xia, Zhiyu Huang, Bolei Zhou, and Jiaqi Ma.
\newblock {V2XPnP}: Vehicle-to-everything spatio-temporal fusion for multi-agent perception and prediction.
\newblock In {\em Proceedings of the IEEE/CVF International Conference on Computer Vision (ICCV)}, pages 25399--25409, 2025.

\bibitem{Lei2022SyncNet}
Zixing Lei, Shunli Ren, Yue Hu, Wenjun Zhang, and Siheng Chen.
\newblock Latency-aware collaborative perception.
\newblock In {\em European Conference on Computer Vision}, pages 316--332, 2022.

\bibitem{Wang2025LRCP}
Junjie Wang and Tomas Nordstr{\"o}m.
\newblock Latency robust cooperative perception using asynchronous feature fusion.
\newblock In {\em Proceedings of the Winter Conference on Applications of Computer Vision (WACV)}, pages 4862--4871, 2025.

\bibitem{Chen2026CATNet}
Gong Chen, Chaokun Zhang, Tao Tang, Pengcheng Lv, Feng Li, and Xin Xie.
\newblock {CATNet}: Collaborative alignment and transformation network for cooperative perception.
\newblock In {\em Proceedings of the IEEE/CVF Conference on Computer Vision and Pattern Recognition (CVPR)}, pages 18724--18733, 2026.

\bibitem{Yu2023FFNet}
Haibao Yu, Yingjuan Tang, Enze Xie, Jilei Mao, Ping Luo, and Zaiqing Nie.
\newblock Flow-based feature fusion for vehicle-infrastructure cooperative {3D} object detection.
\newblock In {\em Advances in Neural Information Processing Systems}, volume~36, pages 34493--34503, 2023.

\bibitem{Wei2023CoBEVFlow}
Sizhe Wei, Yuxi Wei, Yue Hu, Yifan Lu, Yiqi Zhong, Siheng Chen, and Ya~Zhang.
\newblock Asynchrony-robust collaborative perception via bird's eye view flow.
\newblock In {\em Advances in Neural Information Processing Systems}, volume~36, pages 28462--28477, 2023.

\bibitem{Yang2023How2comm}
Dingkang Yang, Kun Yang, Yuzheng Wang, Jing Liu, Zhi Xu, Rongbin Yin, Peng Zhai, and Lihua Zhang.
\newblock {How2comm}: Communication-efficient and collaboration-pragmatic multi-agent perception.
\newblock In {\em Advances in Neural Information Processing Systems}, volume~36, pages 25151--25164, 2023.

\bibitem{Lang2019PointPillars}
Alex~H. Lang, Sourabh Vora, Holger Caesar, Lubing Zhou, Jiong Yang, and Oscar Beijbom.
\newblock {PointPillars}: Fast encoders for object detection from point clouds.
\newblock In {\em Proceedings of the IEEE/CVF Conference on Computer Vision and Pattern Recognition (CVPR)}, pages 12697--12705, 2019.

\bibitem{Zhu2021DeformableDETR}
Xizhou Zhu, Weijie Su, Lewei Lu, Bin Li, Xiaogang Wang, and Jifeng Dai.
\newblock Deformable {DETR}: Deformable transformers for end-to-end object detection.
\newblock In {\em International Conference on Learning Representations}, 2021.

\bibitem{Qi2017PointNet}
Charles~R. Qi, Hao Su, Kaichun Mo, and Leonidas~J. Guibas.
\newblock {PointNet}: Deep learning on point sets for {3D} classification and segmentation.
\newblock In {\em Proceedings of the IEEE Conference on Computer Vision and Pattern Recognition (CVPR)}, pages 652--660, 2017.

\bibitem{Wang2026World4V2X}
Rui Wang, Shuai Wang, Xiangyi Qin, Ze~Yu, and Xiaojun Tan.
\newblock {World4V2X}: A consistency-driven world model for robust {V2X} cooperative perception.
\newblock In {\em Proceedings of the Thirty-Fifth International Joint Conference on Artificial Intelligence}, pages 1749--1757, 2026.

\bibitem{Girshick2015FastRCNN}
Ross Girshick.
\newblock Fast {R-CNN}.
\newblock In {\em Proceedings of the IEEE International Conference on Computer Vision (ICCV)}, pages 1440--1448, 2015.

\bibitem{Lu2023CoAlign}
Yifan Lu, Quanhao Li, Baoan Liu, Mehrdad Dianati, Chen Feng, Siheng Chen, and Yanfeng Wang.
\newblock Robust collaborative {3D} object detection in presence of pose errors.
\newblock In {\em IEEE International Conference on Robotics and Automation}, pages 4812--4818, 2023.

\end{thebibliography}
}

\clearpage
\onecolumn
\captionsetup{skip=4pt}
\appendix
\setcounter{figure}{0}
\setcounter{table}{0}
\setcounter{equation}{0}
\renewcommand{\theHfigure}{supp.\arabic{figure}}
\renewcommand{\theHtable}{supp.\arabic{table}}
\renewcommand{\theHequation}{supp.\arabic{equation}}

\makeatletter
\let\preprint@addcontentsline\addcontentsline
\renewcommand{\addcontentsline}[3]{%
  \ifstrequal{#1}{toc}{\preprint@addcontentsline{stoc}{#2}{#3}}%
    {\preprint@addcontentsline{#1}{#2}{#3}}}
\makeatother
\renewcommand{\thefigure}{S\arabic{figure}}
\renewcommand{\theequation}{S\arabic{equation}}
\renewcommand{\thetable}{S\arabic{table}}

\begingroup
\ifdefined\nolinenumbers\nolinenumbers\fi
\begin{center}
{\Large\bfseries\thetitle\par}
\vspace{0.45em}
{\Large Supplementary Material\par}
\end{center}
\hypersetup{linktoc=all,linkcolor=black}
\setcounter{tocdepth}{2}
\makeatletter
\renewcommand*\l@section[2]{%
  \addvspace{3.5pt}%
  {\bfseries\@dottedtocline{1}{0pt}{1.9em}{#1}{#2}}}
\renewcommand*\l@subsection{\@dottedtocline{2}{1.9em}{2.6em}}
\makeatother
\section*{\contentsname}
\makeatletter
\@starttoc{stoc}
\makeatother
\endgroup

\medskip

\section{Receiver Training and Inference}

\label{sec:supp_receiver_recipe}
\noindent\textbf{Training schedule.}
We first train temporal fusion with the pretrained detector fixed. We then freeze both and train ego-guided retrieval and gated residual enhancement with detection supervision. Finally, we freeze the detector and EG-SEE and train SCBR on the resulting initial boxes. During this last step, a geometry-only auxiliary head gives the point encoder and geometry gate a localization target alongside the full head. Only the full head is used at inference.

\noindent\textbf{Receiver inference.}
The following steps specify which features are cached and where source identity is preserved.
\begin{enumerate}
\item Decode the cooperative messages and retain their point coordinates. Keep the ego points in a separate set. When multiple agents collaborate, their points form the cooperative set in the ego coordinate system.
\item Compute the current spatially fused BEV features $F^s$. EG-SEE aggregates these with aligned spatial fusion outputs from the previous two frames. Ego BEV features guide local retrieval from the current $F^s$, and a gated residual updates the temporal representation. The resulting $F^{st}$ supplies both the detection head and SCBR. Cache the current $F^s$ for subsequent frames.
\item For each receiver-predicted box $b_i$, express the two local point sets in the box coordinate system. Compute the descriptor $\mathbf g_i$ from the box and its full crops before sampling. For the point encoder, sample 96 positions per source, repeating available points for a short crop and using padding with a validity indicator for an empty crop.
\item To obtain two ordered 64-dimensional vectors, use a shared point MLP and max pooling~\cite{Qi2017PointNet} to encode each source separately. Sample $F^{st}$ on a rotated $3\times3$ grid within $b_i$ and project the concatenated samples to a third 64-dimensional vector. Together with the 25-dimensional $\mathbf g_i$, these provide 217 inputs to the regressor. The descriptor also sets the scalar correction gate.
\item Decode the seven gated offsets relative to $b_i$. The refined box retains its initial confidence score. The points, BEV features, and initial box needed for this step are already at the receiver.
\end{enumerate}
Computing the descriptor before fixed-size sampling matters for sparse crops. For example, repeating observations to fill a 96-slot tensor leaves the measured point count and nonempty indicator unchanged. Separate pooling preserves the origin of each local feature vector even though both branches share encoder weights.

\subsubsection*{EG-SEE ablation protocol}

\label{sec:supp_egsee}
The main-paper EG-SEE ablation uses the same 30-epoch training schedule for all residual-enhancement variants, with the backbone and temporal fusion frozen. In the gate ablation, we remove $Z$ from the gate input while keeping temporal fusion active.

\section{SCBR Geometric Descriptor}

\label{sec:supp_geometry}
Figure~\ref{fig:supp_geometry} expands the explicit geometric descriptor used by SCBR. Its inputs are the receiver-generated initial box $b_i$ and the source-separated local point sets $\mathcal Q_i^e$ and $\mathcal Q_i^c$, expressed in the box coordinate system. The descriptor is
\begin{equation}
\mathbf g_i=[\mathbf a_i,\mathbf u_i^e,\mathbf u_i^c,\mathbf r_i]\in\mathbb R^{25},
\end{equation}
with component dimensions $5$, $8$, $8$, and $4$, respectively. Box-context statistics $\mathbf a_i$ combine normalized box dimensions, ego-relative planar distance, and mean normalized source point count. Each $\mathbf u_i^r$ contains the coordinate mean and standard deviation of box-normalized local points, normalized point count, and a nonempty indicator. All statistics use the cropped points before fixed-size sampling.

The relation component $\mathbf r_i$ compares normalized $7\times7$ BEV occupancy histograms using cosine similarities between the ego histogram and zero-padded shifts of the cooperative histogram. It contains the softmax-weighted expected planar shift scaled by the box dimensions, the maximum similarity, and a joint nonempty-support indicator. This component describes cross-source geometry for the refinement network; it does not align or modify the point clouds. The resulting $\mathbf g_i$ is used by both the box regressor and the scalar geometry gate.

\begin{center}
\centering
\begin{minipage}{\textwidth}
\captionsetup{hypcap=false}
\centering
\includegraphics[width=\textwidth]{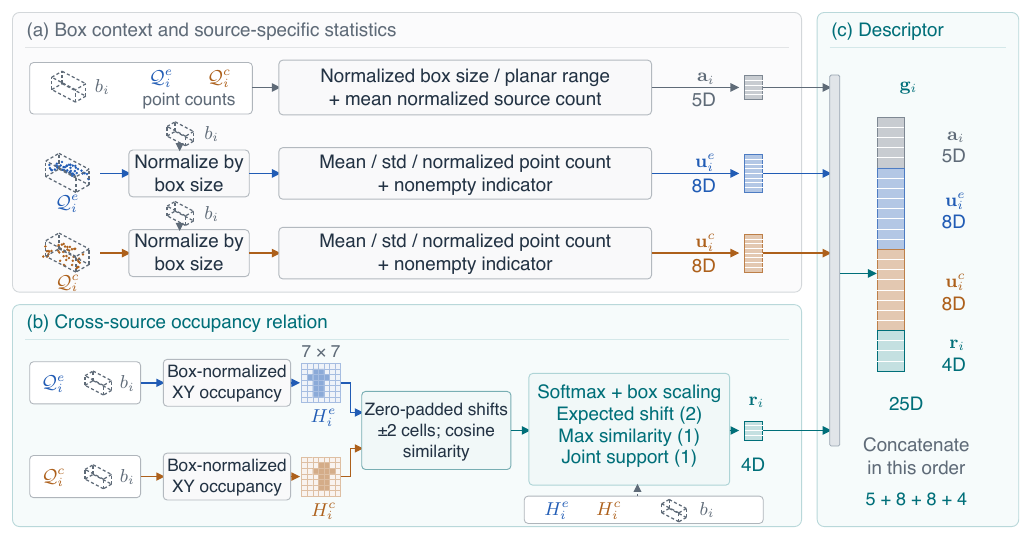}
\captionof{figure}{Construction of the geometric descriptor $\mathbf g_i$ for initial box $b_i$. Superscripts $e$ and $c$ denote ego and cooperative points. For source $r\in\{e,c\}$, $\mathcal Q_i^r$ is the local point set, $H_i^r$ its BEV occupancy histogram, and $\mathbf u_i^r$ its point statistics. The descriptor concatenates the box context $\mathbf a_i$, the two source statistics, and the cross-source relation $\mathbf r_i$.}
\label{fig:supp_geometry}
\end{minipage}
\end{center}

\section{Point Selection and Transmission}

\label{sec:supp_sender}
The sender retains sparse spatial context and allocates additional points by predicted utility for detection and refinement. In each sender-local BEV cell, we order point representatives from coarse to fine on the codec's quantization grid and group them into detail actions. Each action $a$ adds unselected observed points $\mathcal A_a$ to the retained set $\mathcal S$.

\noindent \textbf{Offline utility supervision.}
We evaluate each candidate $\mathcal S\cup\mathcal A_a$ after compression and reconstruction using a frozen reference detector and SCBR. Ground truth and causal history stay fixed as the current cooperative input changes. Let $D_a$ and $R_a$ denote detection and refinement losses, with subscript $0$ indicating the baseline retained set $\mathcal S$ before adding action $a$. The normalized joint objective and action gain are
\begin{equation}
\begin{aligned}
d_0&=\max(|D_0|,10^{-3}),\quad r_0=\max(R_0,10^{-2}),\\
J_a&=D_a/d_0+0.5R_a/r_0,\\
g_a&=(J_0-J_a)/\max(|J_0|,10^{-3}).
\end{aligned}
\label{eq:sender_gain}
\end{equation}
The scales $d_0$ and $r_0$ normalize the two losses. Positive $g_a$ quantifies the relative reduction in the normalized joint loss. We recompute $D_a$ using the frozen detector's training objective, allowing predictions to change. For $R_a$, we fix the initial boxes from reconstructed baseline $\mathcal S$ and their ground-truth matches, and recompute candidate point and BEV features. We evaluate the full SCBR head on these fixed boxes using Smooth L1 and the correction regularizers from Sec.~3.5 of the main paper, with BEV IoU $q_i\geq0.35$. If none match, $R_a=0$.

A small MLP predicts $\hat g_a$ from standardized local geometry, foreground scores, multiscale occupancy increments, retained-context statistics, and the budget. It is trained on training-set interventions with
\begin{equation}
\mathcal L_{\mathrm{gain}}=\frac1M\sum_a
\left((\hat g_a-g_a)/u_g\right)^2,
\label{eq:gain_prediction}
\end{equation}
where $M$ is the number of action samples in the loss average and $u_g$ is a fixed target-normalization scale.

\noindent \textbf{Budgeted allocation and coding.}
At inference, an approximate greedy allocator prioritizes detail actions by
\begin{equation}
\pi_a=\frac{\kappa(0.05+s_a)
\exp[\operatorname{clip}(\hat g_a/\kappa,-2,2)]}
{\max(16,\widehat{\Delta L}_a)}.
\label{eq:priority}
\end{equation}
Here $\pi_a$ is the action priority, $s_a$ is a frozen foreground prior, $\kappa$ scales utility modulation at inference, and $\widehat{\Delta L}_a$ estimates the incremental bit cost. $\operatorname{clip}(x,-2,2)$ limits $x$ to $[-2,2]$. Gains use the initial context, while rate admission tracks accumulated selected occupancy. Bounded codec trials select the longest tested feasible prefix under complete-message budget $B$. The pretrained RENO multiscale sparse occupancy codec~\cite{You2025RENO} encodes the selected points and reconstructs their coordinates at the receiver. The reference receiver and ground truth are used only for offline supervision.

\subsubsection*{Sender supervision}

Table~\ref{tab:supp_sender_results} compares detection-only and joint detection and refinement supervision. For the V2XSet comparison in main-paper Section~4.4, the two variants use the same selector architecture, training data, optimization settings, RENO codec, frozen receiver weights, and evaluation protocol.

\par\smallskip\noindent\makebox[\linewidth][c]{\begin{minipage}{0.96\textwidth}
\centering
\captionof{table}{Sender supervision ablation after SCBR. Cap is the nominal budget and Mean is the measured mean complete-message size per cooperative agent per frame. Gain is the change in BEV AP@0.7 in percentage points.}
\label{tab:supp_sender_results}
\small
\setlength{\tabcolsep}{5pt}
\begin{tabular}{@{}lrrrrrr@{}}
\toprule
 & & \multicolumn{2}{c}{Detection only} & \multicolumn{2}{c}{Detection and refinement} & \\
\cmidrule(lr){3-4}\cmidrule(lr){5-6}
Dataset & Cap (kbit) & Mean (kbit) & AP@0.7 (\%) & Mean (kbit) & AP@0.7 (\%) & Gain (pp)\\
\midrule
OPV2V    & 70  & 61.30 & 93.69  & 60.10  & 93.83  & $+0.14$\\
DAIR-V2X & 70  & 58.10 & 70.10  & 56.80  & 70.25  & $+0.15$\\
V2XSet   & 70  & 62.36 & 85.10  & 61.14  & 85.22  & $+0.12$\\
\bottomrule
\end{tabular}
\end{minipage}}\par\smallskip

\section{Evaluation Protocols}

\label{sec:supp_protocols}

\subsubsection*{Datasets and baseline protocols}

We evaluate on OPV2V~\cite{Xu2022OPV2V}, DAIR-V2X~\cite{Yu2022DAIRV2X}, and V2XSet~\cite{Xu2022V2XViT}. Our evaluated sequences contain 2,170, 1,775, and 2,834 frames, respectively. For main-paper Table~1, we use the same global confidence sorting to compute BEV AP for CoopRefine and for the baseline checkpoints re-evaluated in this work. The OPV2V RAW receiver evaluation uses 32,604 ground-truth instances. The OPV2V 80-kbit result in main-paper Table~1 uses the common-clean protocol with 32,605 instances, matching the baseline re-evaluations. Section~\ref{sec:supp_opv_matched_baselines} gives the matched comparison.

The main comparison combines released-checkpoint re-evaluations and published values. Table~\ref{tab:supp_v2xset_eval_protocols} summarizes the V2XSet settings retained for three released checkpoints. The other re-evaluations use no added pose noise or latency.

\par\nobreak\smallskip\noindent\makebox[\linewidth][c]{\begin{minipage}{0.96\textwidth}
\centering
\captionof{table}{V2XSet released-checkpoint evaluation settings. The last column summarizes frame and annotation checks against the CoopRefine evaluation where applicable.}
\label{tab:supp_v2xset_eval_protocols}
{\small\setlength{\tabcolsep}{7pt}\renewcommand{\arraystretch}{1.12}
\begin{tabular}{@{}lp{0.29\linewidth}p{0.48\linewidth}@{}}
\toprule
Method & Retained native settings & Frame and annotation checks\\
\midrule
V2X-ViT~\cite{Xu2022V2XViT} & Original communication range & Frame order and ground-truth boxes match on all 2,834 frames.\\
InfoCom~\cite{Wei2026InfoCom} & Native evaluation protocol & Ground-truth boxes differ on seven frames.\\
SCOPE~\cite{Yang2023SCOPE} & Pose noise (0.2~m and 0.2$^\circ$) and scene-start handling & 2,815 distinct timestamps across 2,834 scored rows.\\
\bottomrule
\end{tabular}}
\end{minipage}}\par\smallskip

Published entries retain source protocols. CPPC~\cite{Ding2025CPPC} does not specify the overlap dimension or score ordering. The Early Fusion, DiscoNet, and Where2comm results come from the LiDAR-based evaluations in CoLC~\cite{Han2026CoLC}. The published InfoCom result on DAIR-V2X uses supplemented annotations~\cite{Wei2026InfoCom}. The CoGoal3D~\cite{Yang2026CoGoal3D} entry is taken from its original paper. Main-paper Section~4.2 describes the protocol differences.

\subsubsection*{Communication and robustness protocols}

For CoopRefine, we measure the mean complete-message size per agent per frame, including framing overhead. At each evaluated rate, initial detection and SCBR use identical transmitted messages and initial predictions.

The supplementary evaluations use learned point selectors and RENO. They cover nominal caps of 40--180~kbit on OPV2V, 40--160~kbit on DAIR-V2X, and 40, 80, and 120~kbit on V2XSet. On all three datasets, the two uncapped settings have measured means of 524.288 and 2,097.152~kbit, equivalent to 16 and 18 in $\log_2$ bytes.

The published communication points come from supplementary Table~11 of CoLC~\cite{Han2026CoLC} (Where2comm, CoSDH, and CoLC) and Table~1 of InfoCom~\cite{Wei2026InfoCom}, using the reported evaluation protocols. CoLC computes payload size from the number of transmitted elements and their bit widths, using 32 bits per element by default and 16 bits for CoSDH features. InfoCom reports an estimated payload of 7.875~KB per agent on V2XSet. The robustness reference curves are the published DAIR-V2X results in supplementary Tables~16 and~20 of CoLC~\cite{Han2026CoLC}. Our paired robustness analysis uses the same 1,582 frames, point inputs, and confidence scores at each perturbation level.

\section{SCBR Ablations}

\subsection{Ablation protocols and RoI baseline}

\label{sec:supp_head_comparisons}

\noindent\textbf{Input ablation (Table~2).}
We evaluate on uncompressed point clouds (RAW) and change only SCBR inputs at inference. For each dataset, we hold the trained SCBR weights, initial boxes, and confidence scores fixed and report globally sorted BEV AP. Removing a point source also recomputes its dependent geometric descriptor terms. On V2XSet, initial detection uses the Stage~1 epoch~13 checkpoint on 2,834 frames with 55,147 ground-truth instances, producing AP@0.7 of 87.264 before and 90.673 after refinement.

\noindent\textbf{V2XSet design ablation (Table~3).}
Each retrained refinement head uses the same initial boxes and confidence scores from the design run's own first-stage cache. We compute the initial AP once when generating this cache with refinement disabled. The initial and refined predictions are scored on the same frames and annotations with the same AP implementation. Table~3 reports 87.367 for initial detection and 91.673 for full SCBR. Section~\ref{sec:supp_source_pooling} details the sampling and pooling controls.

\noindent\textbf{Comparison with a conventional RoI refinement head.} Proposal-aligned refinement is common in two-stage LiDAR detection~\cite{Shi2019PointRCNN,Li2021LiDARRCNN}. Our conventional RoI head pools ego and cooperative points together and combines the pooled feature with box-aligned BEV features to regress a box correction. SCBR pools the two sources separately and uses geometric descriptors in the regressor and gate. The heads have similar parameter counts. With 256-channel BEV input, SCBR has 0.200\,M trainable head parameters, including its auxiliary regressor. For each dataset, both heads use the same number of training epochs and the same GPU hardware for training and inference. At inference, both use the same messages and initial boxes from the joint utility sender setting in main-paper Table~1 (80-kbit cap per cooperative agent per frame). SCBR improves globally sorted BEV AP@0.7 by 0.57, 0.49, and 0.72 percentage points on OPV2V, DAIR-V2X, and V2XSet, respectively. Section~\ref{sec:supp_receiver_runtime} profiles the SCBR receiver.

\begin{samepage}
\subsection{Source-separated point encoding}
\label{sec:supp_source_pooling}

The local branches in SCBR share point-encoder weights. They pool over different sets of points, and their outputs occupy distinct positions in the regression input. We examine what this preserves and how much the trained designs differ in main-paper Table~3.
\par\end{samepage}

\subsubsection*{Pooling by point source}
For feature channel $j$ in a nonempty crop, let $f^e_{i,j}=\max_{p\in Q^e_i}\phi_j(p)$ and $f^c_{i,j}=\max_{p\in Q^c_i}\phi_j(p)$, where $\phi$ is the shared encoder applied to each sampled point's local input features. The regressor receives the ordered pair $(f^e_i,f^c_i)$. A strong response in a channel can therefore be attributed to the ego crop, the cooperative crop, or both. When several agents contribute, their points form the single cooperative group $Q^c_i$.

For example, suppose the largest responses on two channels are $(0.8,0.1)$ for the ego crop and $(0.2,0.9)$ for the cooperative crop. A single maximum over their union would give $(0.8,0.9)$ even if the two sources exchanged observations. The ordered pair would change. This example illustrates the pooling operation. The trained merged control in Table~3 pools two interleaved groups from the union so that the regressor still receives two vectors.

\subsubsection*{Comparison of SCBR variants}
\par\smallskip\noindent\makebox[\linewidth][c]{\begin{minipage}{0.96\textwidth}\centering
\captionof{table}{Within-run BEV AP@0.7 (\%) from main-paper Table~3. The first two variants disable the four cross-source occupancy cues. The final columns give percentage-point differences between the indicated variants.}\label{tab:detail_srcdesign}
{\small\renewcommand{\arraystretch}{1.04}\setlength{\tabcolsep}{5pt}
\begin{tabular}{@{}lrrrrr@{}}\toprule
Dataset & Merged (M) & Separated (S) & Full SCBR (F) & S $-$ M & F $-$ S\\\midrule
OPV2V & 94.223 & 94.664 & 95.084 & 0.441 & 0.420\\
DAIR-V2X & 71.325 & 71.765 & 72.365 & 0.440 & 0.600\\
V2XSet & 90.369 & 90.727 & 91.673 & 0.358 & 0.946\\\bottomrule
\end{tabular}}\end{minipage}}\par\smallskip

Both variants use 192 sampling slots per proposal. Merged samples from the union of ego and cooperative points and pools two interleaved groups. Separated reserves 96 slots and pools independently for each source. The sampled points can differ, especially when one source has sparse returns. The S--M column in Table~\ref{tab:detail_srcdesign} therefore measures the combined effect of sampling and grouping.

\noindent\textbf{Pooling with identical point samples.}
To isolate the effect of grouping by source, we give both variants the same sampled points for each proposal. Both variants produce two pooled feature vectors. The mixed variant forms two groups without using source identity, while the source-separated variant pools ego and cooperative points independently. Source-separated pooling improves BEV AP@0.7 on all three datasets (Table~\ref{tab:detail_matched_pooling}).

\par\smallskip\noindent\makebox[\linewidth][c]{\begin{minipage}{0.96\textwidth}\centering
\captionof{table}{Effect of source-separated pooling with identical point samples. Gains are relative to mixed pooling.}\label{tab:detail_matched_pooling}
{\small\setlength{\tabcolsep}{7pt}
\begin{tabular}{@{}lr@{}}\toprule
Dataset & BEV AP@0.7 gain (pp)\\\midrule
OPV2V & $+0.432$\\
DAIR-V2X & $+0.426$\\
V2XSet & $+0.355$\\
\bottomrule
\end{tabular}}\end{minipage}}\par\smallskip

\subsubsection*{Cross-source occupancy cues}
The $F-S$ column in Table~\ref{tab:detail_srcdesign} isolates the four cross-source occupancy cues defined in Section~\ref{sec:supp_geometry}, with source-separated sampling and pooling active in both variants. The remaining descriptor entries supply box context and per-source statistics. Section~\ref{sec:supp_head_comparisons} compares the complete refinement heads on the main-table compressed input.

\noindent\textbf{Fixed correction gate.} The fixed gate in main-paper Table~3 uses the learned gate's initial value, $\sigma(-3)\approx 0.047$. The ablation jointly changes the correction scale during training and inference and removes conditioning on geometric descriptors.

\section{Results by Dataset}

\label{sec:supp_additional_measurements}

\subsubsection*{Localization across datasets}

Table~\ref{tab:supp_matched_geometry} measures translation and orientation at the nominal 80-kbit budget. Initial predictions are visited in decreasing confidence order. We select the ground-truth box with the greatest BEV overlap and retain the pair if its IoU is at least 0.5 and that ground-truth box is still unassigned. Each refined prediction is compared with the same ground-truth box. Center error is the Euclidean distance between centers in the ground plane. For orientation, we compare the longest footprint axes modulo $180^\circ$, using boxes whose long side is more than 1.05 times their short side. This measures footprint alignment and is invariant to a reversal of vehicle heading.
\par\smallskip\noindent\makebox[\linewidth][c]{\begin{minipage}{0.96\textwidth}
\centering
\captionof{table}{Localization on fixed initial matches at a nominal 80-kbit budget. For two-value entries, the order is initial detection / SCBR. IoU changes are computed per pair before taking percentiles.}
\label{tab:supp_matched_geometry}
\small\setlength{\tabcolsep}{2.5pt}
\begin{tabular}{@{}lrrr@{}}
\toprule
Metric & OPV2V & DAIR-V2X & V2XSet \\
\midrule
Matched pairs & 31,713 & 23,417 & 50,276 \\
Center error (cm) & 13.72 / 11.61 & 20.52 / 18.95 & 17.32 / 15.35 \\
Axis error (deg.) & 1.447 / 1.202 & 2.562 / 2.466 & 2.168 / 1.698 \\
Mean BEV IoU & .8861 / .9032 & .8253 / .8367 & .8533 / .8720 \\
\midrule
10th pct. $\Delta$IoU & $-.0113$ & $-.0260$ & $-.0094$ \\
Median $\Delta$IoU & .0132 & .0080 & .0150 \\
90th pct. $\Delta$IoU & .0503 & .0525 & .0518 \\
IoU improved (\%) & 75.3 & 62.7 & 78.0 \\
\bottomrule
\end{tabular}
\end{minipage}}\par\smallskip
The median paired change in IoU is positive on all three datasets, although some boxes lose overlap. Tables~\ref{tab:detail_opvtrans}, \ref{tab:detail_dairtrans}, and~\ref{tab:detail_v2xsettrans} detail upward and downward crossings of IoU~0.7 for the fixed matches. Figure~\ref{fig:supp_iou_threshold_transitions} shows the fraction of eligible matches crossing in each direction. These counts cover the full matched populations without stratification by crop occupancy, initial error, or pose noise. AP also depends on all scored detections and their confidence ordering.

\par\smallskip\noindent\makebox[\linewidth][c]{\begin{minipage}{0.96\textwidth}\centering
\includegraphics[width=0.94\linewidth]{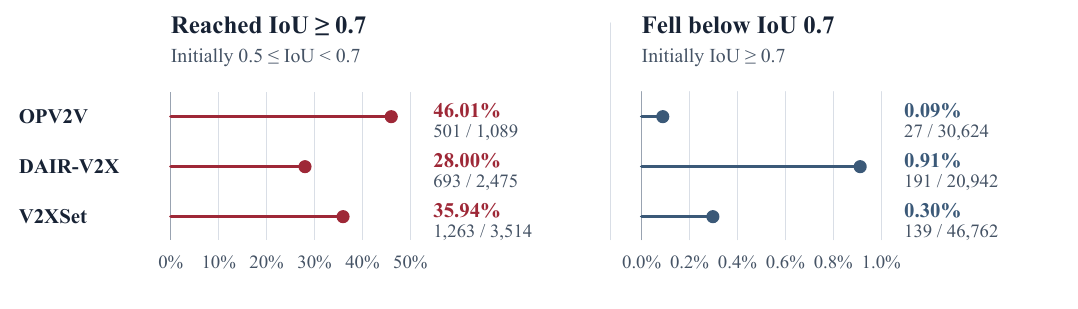}
\captionof{figure}{BEV IoU threshold crossings after SCBR on fixed detection--ground-truth matches at the 80-kbit cap. Left: initially matched boxes with IoU in $[0.5,0.7)$ that reach $0.7$. Right: initially matched boxes with IoU at or above $0.7$ that fall below it. Labels give crossing counts over eligible matches. The DAIR-V2X counts come from the fixed-match evaluation in Table~\ref{tab:detail_dairtrans}.}
\label{fig:supp_iou_threshold_transitions}
\end{minipage}}\par\smallskip

\subsection{OPV2V}

The OPV2V sweep evaluates 2,170 frames with 32,604 ground-truth vehicles. At each operating point, initial detection and SCBR use the same compressed observations and detection scores. Table~\ref{tab:detail_opvrate} reports absolute BEV AP@0.7 for the listed operating points.

\subsubsection*{Accuracy across communication rates}

\par\smallskip\noindent\makebox[\linewidth][c]{\begin{minipage}{0.96\textwidth}\centering
\captionsetup{skip=4pt}
\captionof{table}{OPV2V refinement across communication settings. Cap is the nominal budget and Mean is the measured mean complete-message size, both in kbit per cooperative agent per frame. A dash indicates that no cap was imposed. AP is globally confidence-sorted BEV AP@0.7 (\%), and Gain is the paired change in percentage points. Gains at 40 and 120~kbit are computed before AP rounding.}\label{tab:detail_opvrate}
{\small\renewcommand{\arraystretch}{1.0}\setlength{\tabcolsep}{6pt}
\begin{tabular}{@{}rrrrr@{}}\toprule
Cap (kbit) & Mean (kbit) & Initial AP@0.7 (\%) & SCBR AP@0.7 (\%) & Gain (pp)\\\midrule

40 & 36.287 & 88.338 & 90.175 & 1.836\\
60 & 47.510 & 91.472 & 93.087 & 1.615\\
80 & 72.737 & 92.749 & 94.534 & 1.785\\
100 & 86.072 & 92.801 & 94.554 & 1.753\\
120 & 99.823 & 92.835 & 94.585 & 1.751\\
180 & 100.093 & 92.866 & 94.619 & 1.753\\

--- & 524.288 & 92.914 & 94.759 & 1.845\\
--- & 2,097.152 & 92.964 & 94.812 & 1.848\\
\bottomrule\end{tabular}}\end{minipage}}\par\smallskip

At the 80-kbit cap, the scores in Table~\ref{tab:detail_opvrate} increase from 92.749 to 94.534, a gain of 1.785 percentage points. Increasing the cap from 120 to 180~kbit adds 0.270~kbit to the mean message size, while the refined AP@0.7 rises from 94.585 to 94.619.

\subsubsection*{Communication volume}

\par\smallskip\noindent\makebox[\linewidth][c]{\begin{minipage}{0.96\textwidth}\centering
\captionsetup{skip=4pt}
\captionof{table}{OPV2V communication accounting for 3,445 distinct cooperative messages over the 2,170 scored frames. Geometry payload and complete message are averaged over messages. The last column divides the total transmitted bits by the number of scored frames. All rates use decimal kbit.}\label{tab:detail_opvbytes}
{\small\renewcommand{\arraystretch}{1.0}\setlength{\tabcolsep}{6pt}
\begin{tabular}{@{}rrrr@{}}\toprule
Cap (kbit) & Geometry payload & Complete message & Total per scored frame\\\midrule
40 & 26.495 & 36.287 & 57.608\\
60 & 35.478 & 47.510 & 75.425\\
80 & 53.354 & 72.737 & 115.475\\
100 & 66.680 & 86.072 & 136.644\\
120 & 75.286 & 99.823 & 158.474\\
\bottomrule\end{tabular}}\end{minipage}}\par\smallskip

The two denominators address different questions. The per-message average describes one sender; the per-frame total also reflects how many cooperative streams contribute. SCBR reads the points held at the receiver and adds zero bytes to either quantity.

\subsubsection*{BEV IoU threshold crossings}

\par\smallskip\noindent\makebox[\linewidth][c]{\begin{minipage}{0.96\textwidth}\centering
\captionof{table}{OPV2V fixed-match transitions at the 80-kbit reference operating point. Entries count the same prediction and ground-truth box before and after SCBR. A corrected box can fall below 0.5 and remains in its original row.}\label{tab:detail_opvtrans}
{\small\renewcommand{\arraystretch}{1.04}\setlength{\tabcolsep}{6pt}
\begin{tabular}{@{}lrrr@{}}\toprule
Initial BEV IoU & Refined IoU $<0.7$ & Refined IoU $\geq0.7$ & Total\\\midrule
$[0.5,0.7)$ & 588 & 501 & 1,089\\
$\geq0.7$ & 27 & 30,597 & 30,624\\
\midrule
All matched boxes & 615 & 31,098 & 31,713\\
\bottomrule\end{tabular}}\end{minipage}}\par\smallskip

Of the 1,089 matched vehicles below 0.7 initially, 501 (46.01\%) reach the threshold. Among 30,624 initially above or at the threshold, 27 (0.09\%) fall below it. The net increase is 474 boxes within this fixed population. AP additionally depends on unmatched predictions and confidence ordering.

\subsubsection*{Qualitative refinement examples}

\label{sec:supp_additional_example}
Figure~\ref{fig:supp_additional_box} shows the point evidence for three vehicles under the OPV2V 80-kbit cap.

\par\nobreak\smallskip\noindent\makebox[\linewidth][c]{\begin{minipage}{0.96\textwidth}\centering
\includegraphics[width=0.84\linewidth]{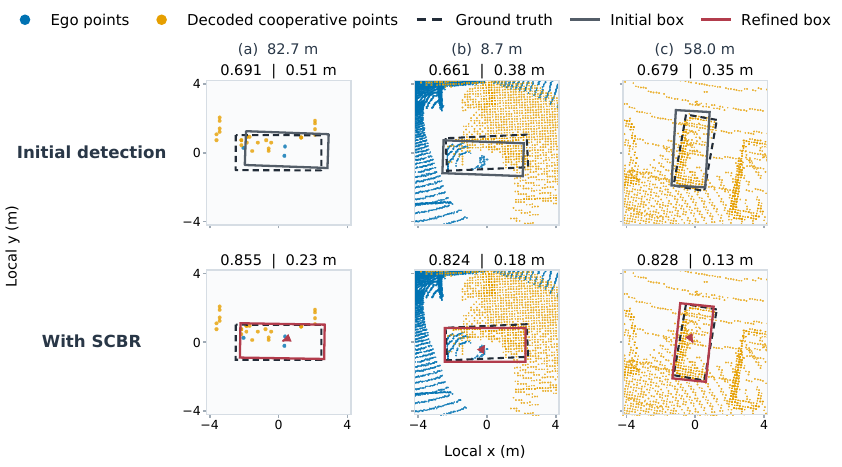}
\captionof{figure}{Point-guided box correction on OPV2V. Each column shows one receiver-predicted box (top) and its refinement (bottom). Blue and orange points are ego and received cooperative observations. The dashed outline is ground truth, and the arrow marks the change in predicted center. Each panel reports BEV IoU and center error. Distances are measured from the ego agent.}
\label{fig:supp_additional_box}
\end{minipage}}\par\smallskip

\begin{samepage}
The two rows use identical point inputs and axes within each column. This layout makes it possible to trace the change in a predicted footprint relative to individual returns. The first two columns revisit the examples in the main paper. The third column shows an additional vehicle at 58.0~m. Its planar center error falls from 0.35 to 0.13~m and its BEV IoU rises from 0.679 to 0.828, crossing the 0.7 threshold at the original detection confidence.

\noindent\textbf{Example selection and display.}
The display is centered on the ground-truth footprint and restricted to the object's height range with a 0.15~m margin above and below for legibility. At inference, SCBR crops around the predicted box. The examples were selected to show threshold crossings: each starts below 0.7 IoU, exceeds 0.75 after refinement, and reduces center error by more than 0.15~m before rounding. Table~\ref{tab:supp_matched_geometry} gives the distribution across all fixed matches, including boxes whose IoU decreases.
\par\end{samepage}

\subsection{DAIR-V2X}

DAIR-V2X pairs an ego-vehicle observation with an infrastructure view. We report AP across communication settings, then examine localization on fixed initial detection--ground-truth pairs.

\subsubsection*{Accuracy across communication rates}

\par\smallskip\noindent\makebox[\linewidth][c]{\begin{minipage}{0.96\textwidth}\centering
\captionof{table}{DAIR-V2X refinement across communication settings. Cap is the nominal budget and Mean is the measured mean complete-message size, both in kbit per cooperative agent per frame. A dash indicates that no cap was imposed. AP is BEV AP@0.7 (\%), and Gain is the paired change in percentage points.}\label{tab:detail_dairrate}
{\small\renewcommand{\arraystretch}{1.04}\setlength{\tabcolsep}{6pt}
\begin{tabular}{@{}rrrrr@{}}\toprule
Cap (kbit) & Mean (kbit) & Initial AP@0.7 (\%) & SCBR AP@0.7 (\%) & Gain (pp)\\\midrule
40 & 34.699 & 65.624 & 66.853 & 1.229\\
60 & 44.435 & 67.643 & 69.289 & 1.646\\
80 & 69.245 & 69.268 & 71.141 & 1.873\\

100 & 84.717 & 69.581 & 71.513 & 1.932\\
120 & 108.905 & 69.775 & 71.769 & 1.994\\
140 & 122.881 & 69.984 & 72.067 & 2.083\\
160 & 134.798 & 70.084 & 72.290 & 2.206\\

--- & 524.288 & 71.096 & 73.314 & 2.218\\
--- & 2,097.152 & 71.125 & 73.355 & 2.230\\
\bottomrule\end{tabular}}\end{minipage}}\par\smallskip

The paired gain is 1.229 points at the 40-kbit cap and 2.230 points at a measured mean of 2,097.152~kbit. At each rate, the two branches have identical input messages. Comparisons across rates also change the observations available for initial detection.

\subsubsection*{Raw and compressed input}

\par\smallskip\noindent\makebox[\linewidth][c]{\begin{minipage}{0.96\textwidth}\centering
\captionof{table}{DAIR-V2X main-table configurations. Both receiver stages are evaluated within each row. RAW gives the receiver uncompressed points. The compressed row uses the joint utility sender under an 80-kbit cap. AP values are percentages.}\label{tab:detail_dairjoint}
{\small\renewcommand{\arraystretch}{1.04}\setlength{\tabcolsep}{6pt}
\begin{tabular}{@{}lrrrrr@{}}\toprule
Input & Mean kbit & Initial @0.5 & SCBR @0.5 & Initial @0.7 & SCBR @0.7\\\midrule
RAW & --- & 81.15 & 81.60 & 70.03 & 72.36\\
Joint utility sender & 69.25 & 79.68 & 80.09 & 69.27 & 71.14\\
\bottomrule\end{tabular}}\end{minipage}}\par\smallskip

The compressed row of Table~\ref{tab:detail_dairjoint} reports the 80-kbit operating point from Table~\ref{tab:detail_dairrate} to two decimal places and adds the 0.41-point gain at IoU~0.5.

\subsubsection*{BEV IoU threshold crossings}

\par\smallskip\noindent\makebox[\linewidth][c]{\begin{minipage}{0.96\textwidth}\centering
\captionof{table}{DAIR-V2X fixed-match transitions in a separate evaluation at the nominal 80-kbit cap. Each entry counts prediction--ground-truth pairs whose match is held fixed through refinement. A corrected box can fall below 0.5 and remains in its original row.}\label{tab:detail_dairtrans}
{\small\renewcommand{\arraystretch}{1.04}\setlength{\tabcolsep}{6pt}
\begin{tabular}{@{}lrrr@{}}\toprule
Initial BEV IoU & Refined IoU $<0.7$ & Refined IoU $\geq0.7$ & Total\\\midrule
$[0.5,0.7)$ & 1,782 & 693 & 2,475\\
$\geq0.7$ & 191 & 20,751 & 20,942\\
\midrule
All matched boxes & 1,973 & 21,444 & 23,417\\
\bottomrule\end{tabular}}\end{minipage}}\par\smallskip

Table~\ref{tab:detail_dairtrans} counts IoU transitions among 23,417 matched boxes from its own saved predictions on 1,775 frames with 29,230 ground-truth instances. Of these, 693 of 2,475 (28.00\%) cross upward and 191 of 20,942 (0.91\%) cross downward, for a net gain of 502 boxes at IoU~0.7 or higher. The compressed-input AP scores in Tables~\ref{tab:detail_dairrate} and~\ref{tab:detail_dairjoint} come from the rate evaluation, which scores all predictions in confidence order.

\subsubsection*{Localization by target distance}

Figure~\ref{fig:supp_dair_localization_distance} shows localization changes by distance on DAIR-V2X with RAW input. We keep the initial detection--ground-truth matches and confidence scores fixed. Across all 24,433 initial matches at IoU $\geq 0.5$, SCBR reduces mean planar center error from 0.2107 to 0.1920~m and raises mean BEV IoU from 0.8225 to 0.8349.

\par\smallskip\noindent\makebox[\linewidth][c]{\begin{minipage}{0.96\textwidth}\centering
\includegraphics[width=0.94\linewidth]{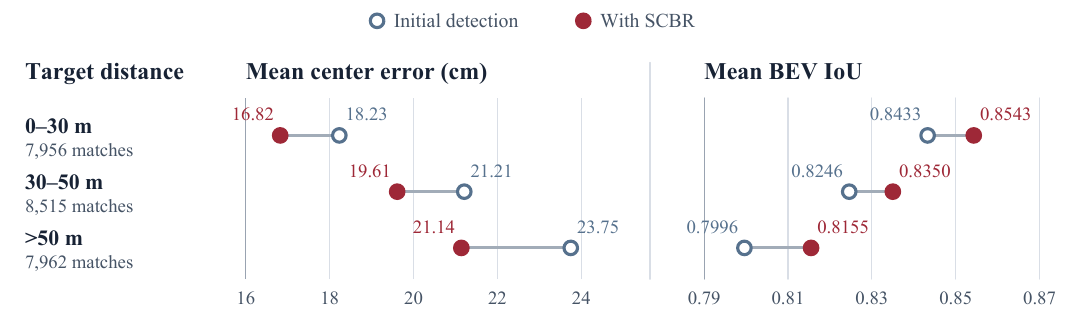}
\captionof{figure}{DAIR-V2X localization by target distance under RAW input. Each row uses the same initial detection--ground-truth matches before and after SCBR. The left panel shows mean planar center error, and the right panel shows mean BEV IoU. Counts indicate the number of matched boxes in each group.}
\label{fig:supp_dair_localization_distance}
\end{minipage}}\par\smallskip

\subsubsection*{Transmitted points and box refinement}

Figure~\ref{fig:supp_dair_transmitted_points} traces one DAIR-V2X frame from the roadside point cloud to the receiver's box correction. The reference sender uses a nominal 80-kbit cap. The same decoded points support both initial detection and SCBR.

\par\nobreak\smallskip\noindent\makebox[\linewidth][c]{\begin{minipage}{0.96\textwidth}\centering
\includegraphics[width=\linewidth]{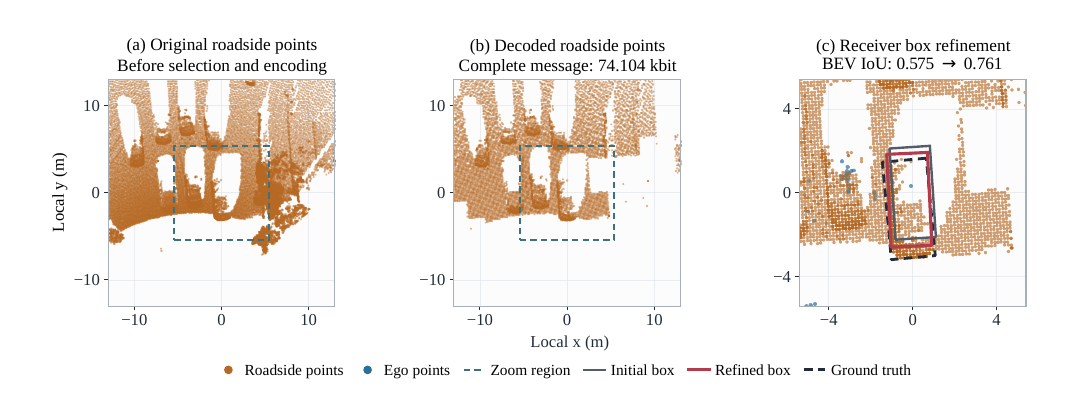}
\captionof{figure}{Roadside point transmission and box refinement on DAIR-V2X. (a) and (b) show the original and decoded roadside points in the same ego-frame window. (c) enlarges the marked region and overlays the ego and decoded roadside points, the initial and refined boxes, and the same ground-truth box. The zoom applies a shared height slice for visualization. Axes are centered on the initial box. We report the complete message size for this frame and BEV IoU before and after refinement.}\label{fig:supp_dair_transmitted_points}
\end{minipage}}\par\smallskip

\subsubsection*{Pose error and communication delay}

The two DAIR-V2X perturbation sweeps use the same 1,582 frames and 26,390 ground-truth instances. The delay sweep keeps the ego observation current and selects an earlier infrastructure observation from the same scene. The pose-noise level is the standard deviation in meters for planar translation and in degrees for yaw. Each sweep has its own zero-perturbation evaluation.
\par\smallskip\noindent\makebox[\linewidth][c]{\begin{minipage}{0.96\textwidth}
\centering
\captionof{table}{Directly measured DAIR-V2X subset BEV AP@0.7 (\%) with RAW input. Each pair is initial detection / SCBR. The dash in the measured median extra lag column denotes the zero-delay control. Main-paper Figure~6 adds the change from each sweep's zero level to the corresponding full-set clean AP.}
\label{tab:supp_robust_absolute}
\small\setlength{\tabcolsep}{6pt}
\begin{tabular}{@{}rrrrr@{}}
\toprule
 \multicolumn{3}{c}{Communication delay} & \multicolumn{2}{c}{Pose perturbation}\\
\cmidrule(lr){1-3}\cmidrule(l){4-5}
Nominal (ms) & Median extra lag (ms) & Initial / SCBR & Noise (m/deg.) & Initial / SCBR \\
\midrule
0   & ---   & 69.11 / 71.41 & 0.0 & 69.10 / 71.44 \\
100 & 98.6  & 65.55 / 66.89 & 0.2 & 65.75 / 67.42 \\
200 & 198.3 & 62.85 / 64.10 & 0.4 & 62.56 / 63.55 \\
300 & 297.2 & 62.38 / 63.65 & 0.6 & 61.14 / 61.91 \\
400 & 395.7 & 61.93 / 63.30 & 0.8 & 60.55 / 61.29 \\
500 & 495.3 & 61.42 / 62.76 & 1.0 & 60.10 / 60.94 \\
\bottomrule
\end{tabular}
\end{minipage}}\par\smallskip
Table~\ref{tab:supp_robust_absolute} shows how much correction remains possible for the same perturbed input. At 500~ms, for example, refinement raises AP from 61.42 to 62.76. Both values remain below the corresponding zero-delay scores.

\subsection{V2XSet}

V2XSet includes multiple cooperative agents. At each operating point, SCBR and initial detection see identical messages from the selected agents. Table~\ref{tab:detail_v2xrate} reports paired AP at the listed operating points.

\subsubsection*{Accuracy across communication rates}

\par\smallskip\noindent\makebox[\linewidth][c]{\begin{minipage}{0.96\textwidth}\centering
\captionof{table}{V2XSet refinement across communication settings. Cap is the nominal budget and Mean is the measured mean complete-message size, both in kbit per cooperative agent per frame. A dash indicates that no cap was imposed. AP is globally confidence-sorted BEV AP@0.7 (\%), and Gain is the paired change in percentage points. The 80-kbit row uses the final joint utility sender.}\label{tab:detail_v2xrate}
{\small\renewcommand{\arraystretch}{1.04}\setlength{\tabcolsep}{6pt}
\begin{tabular}{@{}rrrrr@{}}\toprule
Cap (kbit) & Mean (kbit) & Initial AP@0.7 (\%) & SCBR AP@0.7 (\%) & Gain (pp)\\\midrule
40 & 35.742 & 78.527 & 81.222 & 2.695\\
80 & 61.674 & 83.478 & 86.124 & 2.646\\
120 & 95.265 & 84.543 & 87.129 & 2.586\\

--- & 524.288 & 85.943 & 88.544 & 2.601\\
--- & 2,097.152 & 86.531 & 89.224 & 2.693\\
\bottomrule\end{tabular}}\end{minipage}}\par\smallskip

Table~\ref{tab:supp_v2x_operating_points} compares the joint utility sender with the reference sender under the same nominal cap.

\par\smallskip\noindent\makebox[\linewidth][c]{\begin{minipage}{0.96\textwidth}
\centering
\captionof{table}{V2XSet operating points at the same nominal 80-kbit cap. Both senders use RENO. The reference sender uses an earlier learned point selector trained without the joint detection and refinement utility objective. The joint utility sender uses a selector trained with this objective. Mean is the measured complete-message size in kbit. AP values are BEV AP@0.7 (\%).}
\label{tab:supp_v2x_operating_points}
\small
\setlength{\tabcolsep}{2.7pt}
\begin{tabular}{@{}lrrrr@{}}
\toprule
Sender & Mean & Initial & SCBR & $\Delta$ (pp)\\
\midrule
Reference sender & 63.203 & 82.375 & 84.965 & $+2.591$\\
Joint utility sender & 61.674 & 83.478 & 86.124 & $+2.646$\\
\bottomrule
\end{tabular}
\end{minipage}}\par\smallskip

Each gain is the change from initial detection to SCBR for the same sender. The reference-sender gain is computed before rounding AP.

\subsubsection*{BEV IoU threshold crossings}

\par\smallskip\noindent\makebox[\linewidth][c]{\begin{minipage}{0.96\textwidth}\centering
\captionof{table}{V2XSet fixed-match transitions at the 80-kbit reference operating point. Entries count the same prediction and ground-truth box before and after SCBR. A corrected box can fall below 0.5 and remains in its original row.}\label{tab:detail_v2xsettrans}
{\small\renewcommand{\arraystretch}{1.04}\setlength{\tabcolsep}{6pt}
\begin{tabular}{@{}lrrr@{}}\toprule
Initial BEV IoU & Refined IoU $<0.7$ & Refined IoU $\geq0.7$ & Total\\\midrule
$[0.5,0.7)$ & 2,251 & 1,263 & 3,514\\
$\geq0.7$ & 139 & 46,623 & 46,762\\
\midrule
All matched boxes & 2,390 & 47,886 & 50,276\\
\bottomrule\end{tabular}}\end{minipage}}\par\smallskip

Of the 3,514 initially matched vehicles in $[0.5,0.7)$, 1,263 (35.94\%) cross upward. Among 46,762 matched vehicles already at or above 0.7, 139 (0.30\%) cross downward. This gives 1,124 additional boxes at or above 0.7 on the fixed matches across 2,834 frames.

\subsubsection*{Effect of confidence ordering on released baselines}

\par\smallskip\noindent\makebox[\linewidth][c]{\begin{minipage}{0.96\textwidth}\centering
\captionof{table}{V2XSet released-checkpoint re-evaluations. Within each row the evaluated detections and labels are held fixed. The first pair of metrics retains the frame accumulation order; the second applies global confidence sorting. All entries are BEV AP (\%).}\label{tab:detail_v2xbaselines}
{\small\renewcommand{\arraystretch}{1.04}\setlength{\tabcolsep}{6pt}
\begin{tabular}{@{}lrrrrr@{}}\toprule
Method & GT instances & \multicolumn{2}{c}{Frame order} & \multicolumn{2}{c}{Global sorting}\\\midrule
 &  & @0.5 & @0.7 & @0.5 & @0.7\\
V2X-ViT & 55,147 & 88.24 & 71.23 & 91.56 & 79.44\\
SCOPE & 55,147 & 87.54 & 75.66 & 90.80 & 82.05\\
InfoCom & 55,156 & 87.10 & 75.88 & 92.72 & 84.85\\
\bottomrule\end{tabular}}\end{minipage}}\par\smallskip

Main-paper Table~1 uses the global sorting columns for all three checkpoints. The frame-order columns show how the AP changes when only the confidence ordering changes. The globally sorted BEV AP@0.7 scores are 8.21, 6.39, and 8.97 percentage points higher, respectively. Section~\ref{sec:supp_protocols} details the evaluation inputs.

\subsubsection*{Pose error and communication delay}

We evaluate the RAW receiver under two perturbations of the cooperative observation. Both sweeps use the same epoch-46 refinement head. At each operating point the initial and refined predictions come from the same detector pass. Figure~\ref{fig:v2xstress} plots absolute scores on the evaluated sequence with the clean operating point measured in this experiment.

\definecolor{crGraphInk}{rgb}{0.31,0.36,0.41}\definecolor{crGraphRed}{rgb}{0.68,0.16,0.20}\definecolor{crGraphGrid}{rgb}{0.83,0.85,0.87}

\par\smallskip\noindent\makebox[\linewidth][c]{\begin{minipage}{0.96\textwidth}\centering\setlength{\unitlength}{1pt}
\begin{picture}(451,163)%
\put(0.00,158.00){\makebox(0,0)[l]{\small BEV AP@0.7 (\%)}}%
{\color{crGraphGrid}\linethickness{0.35pt}\qbezier(28.00,39.00)(119.50,39.00)(211.00,39.00)}%
\put(23.00,39.00){\makebox(0,0)[r]{\small 30}}%
{\color{crGraphGrid}\linethickness{0.35pt}\qbezier(28.00,71.00)(119.50,71.00)(211.00,71.00)}%
\put(23.00,71.00){\makebox(0,0)[r]{\small 50}}%
{\color{crGraphGrid}\linethickness{0.35pt}\qbezier(28.00,103.00)(119.50,103.00)(211.00,103.00)}%
\put(23.00,103.00){\makebox(0,0)[r]{\small 70}}%
{\color{crGraphGrid}\linethickness{0.35pt}\qbezier(28.00,135.00)(119.50,135.00)(211.00,135.00)}%
\put(23.00,135.00){\makebox(0,0)[r]{\small 90}}%
\put(28.00,29.00){\makebox(0,0)[c]{\small 0.0}}%
\put(64.60,29.00){\makebox(0,0)[c]{\small 0.2}}%
\put(101.20,29.00){\makebox(0,0)[c]{\small 0.4}}%
\put(137.80,29.00){\makebox(0,0)[c]{\small 0.6}}%
\put(174.40,29.00){\makebox(0,0)[c]{\small 0.8}}%
\put(211.00,29.00){\makebox(0,0)[c]{\small 1.0}}%
\put(119.50,16.00){\makebox(0,0)[c]{\small Pose noise $\sigma$ (m / deg.)}}%
{\color{crGraphInk}\linethickness{0.85pt}\qbezier(28.00,130.62)(46.30,124.22)(64.60,117.81)}%
{\color{crGraphInk}\linethickness{0.85pt}\qbezier(64.60,117.81)(82.90,102.14)(101.20,86.47)}%
{\color{crGraphInk}\linethickness{0.85pt}\qbezier(101.20,86.47)(119.50,75.84)(137.80,65.21)}%
{\color{crGraphInk}\linethickness{0.85pt}\qbezier(137.80,65.21)(174.40,55.46)(211.00,45.72)}%
\put(28.00,130.62){\color{crGraphInk}\makebox(0,0){\raisebox{-1.65pt}{\rule{3.3pt}{3.3pt}}}}%
\put(64.60,117.81){\color{crGraphInk}\makebox(0,0){\raisebox{-1.65pt}{\rule{3.3pt}{3.3pt}}}}%
\put(101.20,86.47){\color{crGraphInk}\makebox(0,0){\raisebox{-1.65pt}{\rule{3.3pt}{3.3pt}}}}%
\put(137.80,65.21){\color{crGraphInk}\makebox(0,0){\raisebox{-1.65pt}{\rule{3.3pt}{3.3pt}}}}%
\put(211.00,45.72){\color{crGraphInk}\makebox(0,0){\raisebox{-1.65pt}{\rule{3.3pt}{3.3pt}}}}%
{\color{crGraphRed}\linethickness{0.85pt}\qbezier(28.00,136.07)(46.30,129.36)(64.60,122.65)}%
{\color{crGraphRed}\linethickness{0.85pt}\qbezier(64.60,122.65)(82.90,105.97)(101.20,89.28)}%
{\color{crGraphRed}\linethickness{0.85pt}\qbezier(101.20,89.28)(119.50,77.29)(137.80,65.29)}%
{\color{crGraphRed}\linethickness{0.85pt}\qbezier(137.80,65.29)(174.40,54.77)(211.00,44.25)}%
\put(28.00,136.07){\color{crGraphRed}\circle*{3.8}}%
\put(64.60,122.65){\color{crGraphRed}\circle*{3.8}}%
\put(101.20,89.28){\color{crGraphRed}\circle*{3.8}}%
\put(137.80,65.29){\color{crGraphRed}\circle*{3.8}}%
\put(211.00,44.25){\color{crGraphRed}\circle*{3.8}}%
{\color{crGraphGrid}\linethickness{0.35pt}\qbezier(259.00,39.00)(350.50,39.00)(442.00,39.00)}%
\put(254.00,39.00){\makebox(0,0)[r]{\small 30}}%
{\color{crGraphGrid}\linethickness{0.35pt}\qbezier(259.00,71.00)(350.50,71.00)(442.00,71.00)}%
\put(254.00,71.00){\makebox(0,0)[r]{\small 50}}%
{\color{crGraphGrid}\linethickness{0.35pt}\qbezier(259.00,103.00)(350.50,103.00)(442.00,103.00)}%
\put(254.00,103.00){\makebox(0,0)[r]{\small 70}}%
{\color{crGraphGrid}\linethickness{0.35pt}\qbezier(259.00,135.00)(350.50,135.00)(442.00,135.00)}%
\put(254.00,135.00){\makebox(0,0)[r]{\small 90}}%
\put(259.00,29.00){\makebox(0,0)[c]{\small 0}}%
\put(304.75,29.00){\makebox(0,0)[c]{\small 100}}%
\put(350.50,29.00){\makebox(0,0)[c]{\small 200}}%
\put(396.25,29.00){\makebox(0,0)[c]{\small 300}}%
\put(442.00,29.00){\makebox(0,0)[c]{\small 400}}%
\put(350.50,16.00){\makebox(0,0)[c]{\small Nominal delay (ms)}}%
{\color{crGraphInk}\linethickness{0.85pt}\qbezier(259.00,130.62)(281.88,114.25)(304.75,97.88)}%
{\color{crGraphInk}\linethickness{0.85pt}\qbezier(304.75,97.88)(327.62,81.90)(350.50,65.93)}%
{\color{crGraphInk}\linethickness{0.85pt}\qbezier(350.50,65.93)(396.25,60.09)(442.00,54.24)}%
\put(259.00,130.62){\color{crGraphInk}\makebox(0,0){\raisebox{-1.65pt}{\rule{3.3pt}{3.3pt}}}}%
\put(304.75,97.88){\color{crGraphInk}\makebox(0,0){\raisebox{-1.65pt}{\rule{3.3pt}{3.3pt}}}}%
\put(350.50,65.93){\color{crGraphInk}\makebox(0,0){\raisebox{-1.65pt}{\rule{3.3pt}{3.3pt}}}}%
\put(442.00,54.24){\color{crGraphInk}\makebox(0,0){\raisebox{-1.65pt}{\rule{3.3pt}{3.3pt}}}}%
{\color{crGraphRed}\linethickness{0.85pt}\qbezier(259.00,136.07)(281.88,120.25)(304.75,104.42)}%
{\color{crGraphRed}\linethickness{0.85pt}\qbezier(304.75,104.42)(327.62,86.85)(350.50,69.27)}%
{\color{crGraphRed}\linethickness{0.85pt}\qbezier(350.50,69.27)(396.25,62.62)(442.00,55.97)}%
\put(259.00,136.07){\color{crGraphRed}\circle*{3.8}}%
\put(304.75,104.42){\color{crGraphRed}\circle*{3.8}}%
\put(350.50,69.27){\color{crGraphRed}\circle*{3.8}}%
\put(442.00,55.97){\color{crGraphRed}\circle*{3.8}}%
\put(120.00,2.00){\color{crGraphInk}\makebox(0,0){\raisebox{-1.65pt}{\rule{3.3pt}{3.3pt}}}}%
\put(128.00,2.00){\makebox(0,0)[l]{\small Initial detection}}%
\put(240.00,2.00){\color{crGraphRed}\circle*{3.8}}%
\put(248.00,2.00){\makebox(0,0)[l]{\small With SCBR}}%
\end{picture}
\captionof{figure}{V2XSet RAW robustness. The same axes show how much accuracy remains as alignment deteriorates or collaborator observations age. Markers denote evaluated settings; the lines connect adjacent measurements.}\label{fig:v2xstress}\end{minipage}}\par\smallskip

For pose noise, we perturb the cooperative-to-ego projection in planar translation and yaw. A frame and collaborator use the same Gaussian draw scaled by each noise level; ego pose, collaborator membership, ground truth, and temporal alignment of the ego history stay fixed. For delay, the ego observation remains current while the collaborator contributes an earlier observation. At scene start the implementation clamps to the earliest available frame.

\par\smallskip\noindent\makebox[\linewidth][c]{\begin{minipage}{0.96\textwidth}\centering
\captionof{table}{V2XSet absolute BEV AP@0.7 (\%) under perturbation and the paired SCBR gain (percentage points). The zero-perturbation row gives the clean-input scores for this evaluation.}\label{tab:detail_v2xstress}
{\small\renewcommand{\arraystretch}{1.04}\setlength{\tabcolsep}{6pt}
\begin{tabular}{@{}llrrr@{}}\toprule
Perturbation & Level & Initial & SCBR & $\Delta$ (pp)\\\midrule
Pose noise & 0.0 m / deg. & 87.26 & 90.67 & +3.41\\
 & 0.2 m / deg. & 79.26 & 82.28 & +3.03\\
 & 0.4 m / deg. & 59.67 & 61.42 & +1.76\\
 & 0.6 m / deg. & 46.38 & 46.43 & +0.05\\
 & 1.0 m / deg. & 34.20 & 33.28 & -0.92\\
\midrule
Delay & 0 ms & 87.26 & 90.67 & +3.41\\
 & 100 ms & 66.80 & 70.89 & +4.09\\
 & 200 ms & 46.83 & 48.92 & +2.09\\
 & 400 ms & 39.53 & 40.61 & +1.08\\
\bottomrule\end{tabular}}\end{minipage}}\par\smallskip

At 100~ms of delay, refinement recovers 4.09 AP points on the delayed observations. Even after this correction, AP is 19.78 points below the clean refined score. Pose error exposes a different limit: the gain falls to 0.05 points at $\sigma=0.6$ and reverses to $-0.92$ at $\sigma=1.0$. Local correction therefore depends on sufficient spatial agreement between the two observations. The experiment measures the effect on the complete receiver; it does not isolate which geometric input causes a particular failure.

\section{Receiver Runtime}
\label{sec:supp_receiver_runtime}

SCBR revisits the two point crops surrounding each initial box. Its compute cost therefore depends on the number of detected vehicles as well as the receiver implementation. We report separate measurements for the initial forward pass and for the additional box-refinement operations. This distinction matters when the link is bandwidth constrained but the receiver also has a frame-time budget.

\subsubsection*{Timing protocol}

Both V2XSet profiles use one NVIDIA RTX 5880 Ada GPU at batch size one, with 20 warmup frames followed by 200 timed frames. We synchronize the GPU at stage boundaries and measure elapsed wall-clock time. The initial forward time covers the receiver model up to the detector output. SCBR time covers the incremental refinement stage given the initial boxes. The total is the sum of those two intervals for each frame. Loading, device transfers, native evaluation postprocessing, ground-truth processing, network transit and codec operations fall outside this measurement.

\par\smallskip\noindent\makebox[\linewidth][c]{\begin{minipage}{0.96\textwidth}\centering
\captionof{table}{V2XSet receiver time in ms/frame. The compressed input uses a nominal 80-kbit cap (63.203 kbit measured on average). Percentiles of the combined time are computed from per-frame totals.}\label{tab:detail_profile}
{\small\renewcommand{\arraystretch}{1.04}\setlength{\tabcolsep}{6pt}
\begin{tabular}{@{}lrrrrrr@{}}\toprule
Stage & \multicolumn{3}{c}{RAW points} & \multicolumn{3}{c}{Compressed points}\\\midrule
 & Mean & Median & P95 & Mean & Median & P95\\
Initial forward & 139.45 & 134.75 & 210.47 & 139.75 & 131.62 & 209.74\\
SCBR increment & 80.77 & 67.37 & 168.06 & 77.04 & 65.89 & 168.52\\
Combined & 220.22 & 201.50 & 385.78 & 216.79 & 199.37 & 379.03\\
\bottomrule\end{tabular}}\end{minipage}}\par\smallskip

With compressed input, SCBR raises mean receiver model time by 55.1\% and accounts for 35.5\% of the combined time in Table~\ref{tab:detail_profile}.

\subsubsection*{Runtime by number of initial boxes}

SCBR processes one pair of crops per initial box. Table~\ref{tab:supp_cost_by_boxes} groups frames by the number of initial boxes in the RAW profile, and Figure~\ref{fig:timebars} shows the mean time by stage.

\par\smallskip\noindent\makebox[\linewidth][c]{\begin{minipage}{0.96\textwidth}
\centering
\captionof{table}{Incremental SCBR computation per frame on V2XSet with RAW input. Timings exclude loading, device transfers, codec operations, network transport, and evaluation.}
\label{tab:supp_cost_by_boxes}
\small\setlength{\tabcolsep}{5pt}
\begin{tabular}{@{}lrrr@{}}
\toprule
Initial boxes & Frames & Median (ms) & 95th pct. (ms) \\
\midrule
0--10  & 49  & 35.0  & 43.1 \\
11--25 & 105 & 67.6  & 99.2 \\
26--50 & 40  & 133.9 & 179.6 \\
$>$50  & 6   & 243.9 & 253.3 \\
\bottomrule
\end{tabular}
\end{minipage}}\par\smallskip

\par\smallskip\noindent\makebox[\linewidth][c]{\begin{minipage}{0.96\textwidth}\centering\setlength{\unitlength}{1pt}
\begin{picture}(440,135)
{\color{crGraphGrid}\linethickness{0.35pt}\qbezier(88.00,28.00)(88.00,69.50)(88.00,111.00)}
\put(88.00,20.00){\makebox(0,0)[c]{\small 0}}
{\color{crGraphGrid}\linethickness{0.35pt}\qbezier(151.00,28.00)(151.00,69.50)(151.00,111.00)}
\put(151.00,20.00){\makebox(0,0)[c]{\small 100}}
{\color{crGraphGrid}\linethickness{0.35pt}\qbezier(214.00,28.00)(214.00,69.50)(214.00,111.00)}
\put(214.00,20.00){\makebox(0,0)[c]{\small 200}}
{\color{crGraphGrid}\linethickness{0.35pt}\qbezier(277.00,28.00)(277.00,69.50)(277.00,111.00)}
\put(277.00,20.00){\makebox(0,0)[c]{\small 300}}
{\color{crGraphGrid}\linethickness{0.35pt}\qbezier(340.00,28.00)(340.00,69.50)(340.00,111.00)}
\put(340.00,20.00){\makebox(0,0)[c]{\small 400}}
{\color{crGraphGrid}\linethickness{0.35pt}\qbezier(403.00,28.00)(403.00,69.50)(403.00,111.00)}
\put(403.00,20.00){\makebox(0,0)[c]{\small 500}}
\put(82.00,107.50){\makebox(0,0)[r]{\small 0--10}}
\put(88.00,103.00){\color{crGraphInk}\rule{78.77pt}{9pt}}
\put(166.77,103.00){\color{crGraphRed}\rule{22.39pt}{9pt}}
\put(193.17,107.50){\makebox(0,0)[l]{\small 161}}
\put(82.00,86.50){\makebox(0,0)[r]{\small 11--25}}
\put(88.00,82.00){\color{crGraphInk}\rule{83.49pt}{9pt}}
\put(171.49,82.00){\color{crGraphRed}\rule{45.37pt}{9pt}}
\put(220.86,86.50){\makebox(0,0)[l]{\small 205}}
\put(82.00,65.50){\makebox(0,0)[r]{\small 26--50}}
\put(88.00,61.00){\color{crGraphInk}\rule{103.91pt}{9pt}}
\put(191.91,61.00){\color{crGraphRed}\rule{85.47pt}{9pt}}
\put(281.38,65.50){\makebox(0,0)[l]{\small 301}}
\put(82.00,44.50){\makebox(0,0)[r]{\small $>50$}}
\put(88.00,40.00){\color{crGraphInk}\rule{131.24pt}{9pt}}
\put(219.24,40.00){\color{crGraphRed}\rule{149.48pt}{9pt}}
\put(372.72,44.50){\makebox(0,0)[l]{\small 446}}
\put(55.00,122.00){\makebox(0,0)[c]{\small Initial boxes}}
\put(245.50,4.00){\makebox(0,0)[c]{\small Mean model time per frame (ms)}}
\end{picture}
\captionof{figure}{Mean V2XSet RAW model time by initial proposal count. Gray is initial detection; red is incremental SCBR time. Labels at the end of each bar give the combined mean in milliseconds. Groups contain 49, 105, 40, and 6 frames, respectively.}\label{fig:timebars}\end{minipage}}\par\smallskip

Frames with 11--25 proposals average 132.5~ms for initial detection and 72.0~ms for refinement. The 26--50 group averages 164.9 and 135.7~ms, respectively. These are empirical workload groups: a larger group can have both more objects and more complex input. The six frames above 50 proposals illustrate the upper tail of this profile, but provide limited evidence about its frequency in other driving sequences.

\section{Matched OPV2V Baseline Comparison}
\label{sec:supp_opv_matched_baselines}

CoSDH~\cite{Xu2025CoSDH}, InfoCom~\cite{Wei2026InfoCom}, and CoopRefine share 2,170 frames, collaborator sets, and timestamps, with no added pose noise or delay. The baselines retain their native inference settings. We re-score cached predictions using the same globally confidence-sorted BEV AP evaluator. The common region filters predictions and labels by box center ($|x|\leq140.8$~m, $|y|\leq38.4$~m in ego coordinates), retaining 32,596 of 32,605 ground-truth boxes. CoLC~\cite{Han2026CoLC} provides public code, but we did not find trained OPV2V checkpoints in its official repository for this re-evaluation.

\par\smallskip\noindent\makebox[\linewidth][c]{\begin{minipage}{0.96\textwidth}\centering
\captionof{table}{OPV2V BEV AP (\%) under common-clean inputs. Both common-region AP columns use the same box-center filter. CoopRefine uses the joint utility sender with an 80-kbit cap per cooperative agent per frame.}
\label{tab:supp_opv_matched_baselines}
{\small\renewcommand{\arraystretch}{1.04}\setlength{\tabcolsep}{8pt}
\begin{tabular}{@{}lrrrr@{}}\toprule
 & \multicolumn{2}{c}{Full evaluation} & \multicolumn{2}{c}{Common BEV region}\\
\cmidrule(lr){2-3}\cmidrule(l){4-5}
Method & AP@0.5 & AP@0.7 & AP@0.5 & AP@0.7\\\midrule
CoSDH & 95.602 & 91.914 & 95.629 & 91.940\\
InfoCom & 96.490 & 92.050 & 96.495 & 92.057\\
CoopRefine (80-kbit cap) & \textbf{96.883} & \textbf{94.532} & \textbf{96.895} & \textbf{94.543}\\\bottomrule
\end{tabular}}
\end{minipage}}\par\smallskip

In the common region, CoopRefine gains 2.603 BEV AP@0.7 points over CoSDH and 2.486 over InfoCom. Its complete messages average 79.989~kbit per cooperative agent per frame. Baseline tensor sizes cover different message components.


\end{document}